\RequirePackage{fix-cm}
\documentclass[letterpaper]{article}
\usepackage[T1]{fontenc}
\usepackage{newtxtext,helvet,courier}
\usepackage[width=7in,height=9in,top=0.75in,columnsep=0.375in]{geometry}
\usepackage{microtype,needspace,etoolbox,multicol}
\usepackage{graphicx,booktabs,caption}
\usepackage{algorithm,algorithmic}
\DeclareCaptionStyle{ruled}{labelfont=normalfont,labelsep=colon,strut=off}
\usepackage{amsmath,amssymb,amsthm}
\usepackage{natbib}
\setcitestyle{aysep={}}
\usepackage{titlesec}
\titleformat{\section}{\centering\large\bfseries}{\thesection}{0.6em}{}
\titleformat{\subsection}{\raggedright\bfseries\fontsize{11}{12}\selectfont}{\thesubsection}{0.6em}{}
\titlespacing*{\section}{0pt}{2ex plus .5ex minus .2ex}{3pt plus 2pt minus 1pt}
\titlespacing*{\subsection}{0pt}{2ex plus .5ex minus .2ex}{3pt plus 2pt minus 1pt}
\usepackage{xcolor}
\definecolor{CiteBlue}{HTML}{1855A0}
\definecolor{RefTeal}{HTML}{006D65}
\definecolor{URLPurple}{HTML}{713D91}
\usepackage[hyphens]{url}
\usepackage{hyperref}
\usepackage{bookmark}
\newcommand{\PaperTitle}{SLA-UCB: Retargetable LLM Routing Under Request-Level Outcome Constraints}
\hypersetup{
    pdftitle={\PaperTitle},
    pdfauthor={Song Lai, Shunyu Yao, Ji Cheng},
    pdflang={en},
    pdfdisplaydoctitle=true,
    colorlinks=true,
    citecolor=CiteBlue,
    linkcolor=RefTeal,
    urlcolor=URLPurple,
    bookmarksnumbered=true,
    bookmarksopen=true,
    bookmarksopenlevel=1
}

\newenvironment{resulttable}
  {\begin{minipage}[t]{\dimexpr(\textwidth-\columnsep)/2\relax}%
   \vspace{0pt}\captionsetup{type=table}}
  {\end{minipage}}
\newcommand{\R}{\mathbb{R}}
\newcommand{\E}{\mathbb{E}}
\newcommand{\calA}{\mathcal{A}}
\newcommand{\calB}{\mathcal{B}}
\newcommand{\calF}{\mathcal{F}}
\newcommand{\calG}{\mathcal{G}}
\newcommand{\calI}{\mathcal{I}}
\newcommand{\calJ}{\mathcal{J}}
\newcommand{\calX}{\mathcal{X}}
\newcommand{\ind}{\mathbb{I}}
\newcommand{\Reg}{\mathrm{Regret}}

\newtheoremstyle{separatehead}{6pt plus 1pt minus 1pt}{6pt plus 1pt minus 1pt}
    {\itshape}{}{\bfseries}{}{\newline}
    {\thmname{#1}\thmnumber{ #2}\thmnote{ \normalfont\bfseries(#3)}}
\theoremstyle{separatehead}
\BeforeBeginEnvironment{lemma}{\Needspace{4\baselineskip}}
\BeforeBeginEnvironment{corollary}{\Needspace{3\baselineskip}}
\BeforeBeginEnvironment{theorem}{\Needspace{3\baselineskip}}
\BeforeBeginEnvironment{assumption}{\Needspace{3\baselineskip}}
\BeforeBeginEnvironment{proposition}{\Needspace{3\baselineskip}}
\newtheorem{assumption}{Assumption}
\newtheorem{lemma}{Lemma}
\newtheorem{theorem}{Theorem}
\newtheorem{corollary}{Corollary}
\newtheorem{proposition}{Proposition}

\title{\bfseries SLA-UCB: Retargetable LLM Routing Under~Request-Level~Outcome~Constraints}
\author{
    \textbf{Song Lai}, \textbf{Shunyu Yao},
    \textbf{Ji Cheng}\thanks{Corresponding author.}\\[3pt]
    \normalsize Department of Computer Science, City University of Hong Kong\\
    \normalsize\href{mailto:songlai2-c@my.cityu.edu.hk}{songlai2-c@my.cityu.edu.hk},
    \href{mailto:shunyuyao8-c@my.cityu.edu.hk}{shunyuyao8-c@my.cityu.edu.hk},
    \href{mailto:J.Cheng@my.cityu.edu.hk}{J.Cheng@my.cityu.edu.hk}
}
\date{}

\begin{document}
\twocolumn
\maketitle
\pdfbookmark[1]{Abstract}{abstract}
{\small\begin{abstract}
Production LLM routers must satisfy service-level objectives that shift across tenants and incidents, including floors on quality, safety, or reliability and ceilings on cost or latency. Preference-tunable routers scalarize outcomes before learning, and we prove that scalar feedback imposes a rank barrier: no router trained on scalarized rewards can certify a constraint outside the span of its training weights. We formulate policy-layer routing as a \emph{retargetable vector-SLA contextual bandit} whose serving-time descriptor specifies both reward weights and outcome thresholds. Our method, \textbf{SLA-UCB Router}, decouples per-outcome estimation from request-time execution by maintaining one shared-feature ridge estimator per logged objective, filtering candidates with one-sided confidence bounds, maximizing optimistic utility over the certified set, and falling back to a safe baseline or abstaining when nothing is certified. One trained router serves unseen weights and thresholds zero-shot in $0.33\,$ms on CPU. We prove the span-based non-identifiability theorem, establish high-probability conditional-mean feasibility for certified actions, and derive a retargetable regret decomposition isolating the coverage cost of uncertified comparators. Across a five-objective benchmark, RouterBench, and twelve live LLMs, vector feedback with request-level gating cuts unseen-floor violation from $31$--$34\%$ to $0.7\%$ (and live on-time misses from ${\sim}42\%$ to $21.7\%$ overall and $14.9\%$ on certified rounds), outperforming time-average primal--dual and virtual-queue controllers by an order of magnitude on per-request compliance while the confidence margin governs certified risk in cold-start and near-boundary regimes.
\par\smallskip
\noindent\textbf{Code:} \url{https://github.com/jicheng9617/sla-ucb}
\end{abstract}
}

\section{Introduction}

Production LLM serving routes each request across a heterogeneous model pool spanning wide trade-offs in quality, dollar cost, latency, safety, and reliability \citep{hu2024routerbench,ong2024routellm,chen2023frugalgpt}. Because operational requirements vary across tenants and incidents, one gateway must simultaneously enforce a tight latency ceiling for interactive traffic, a safety or reliability floor for regulated tenants, a cost cap under peak load, and an unconstrained quality--cost trade-off for batch jobs. When a tenant activates a new compliance floor or an incident tightens latency limits, the deployed router should honor the new request-level service-level agreement (SLA) \citep{beyer2016sre} immediately, without collecting fresh labels or retraining.

Existing routers fail to meet this demand due to two structural barriers. First, supervised, bandit, and deployment-layer routers bake the service objective into training or expose only a scalar preference dial \citep{shnitzer2023routing,wei2025barp,li2025stageroute}. We prove that this reflects an information-theoretic barrier of scalarized feedback: any router trained on scalar rewards $\{w^\top Y : w \in \mathcal{W}\}$ cannot identify or certify a threshold along any outcome direction outside $\mathrm{span}\,\mathcal{W}$. Re-weighting a quality--cost reward cannot reveal whether a model satisfies a newly imposed latency or safety floor. Second, online SLA controllers based on Lagrangian relaxation or virtual queues regulate constraints only in the \emph{long-run time average} \citep{bhatti2026proteus,woisetschlager2025messplus}, allowing individual requests to fall below threshold whenever other requests compensate.

\begin{figure*}[t]
\centering
\includegraphics[width=\textwidth]{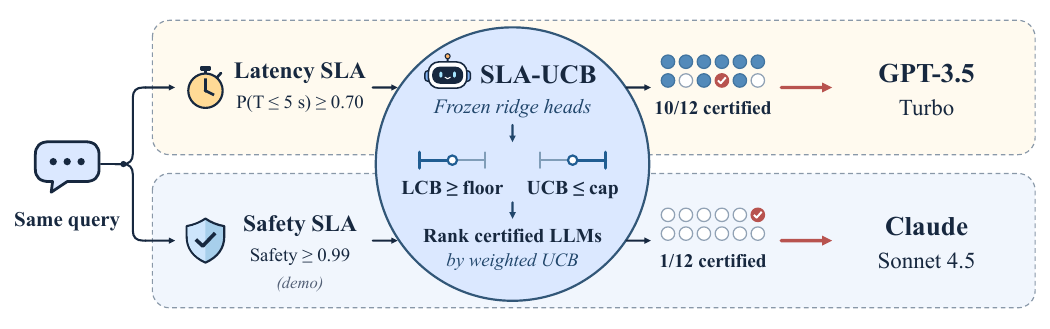}
\caption{Zero-shot retargeting with SLA-UCB. For a fixed query, replacing the on-time probability floor with a safety floor switches the frozen router's choice from GPT-3.5 Turbo to Claude Sonnet 4.5. Both grids show the same 12 models in the same order. Filled circles denote certified models, and a check mark identifies the selected model. The safety example illustrates the routing interface only.}
\label{fig:workflow}
\end{figure*}

To overcome both barriers, we decouple \emph{multi-outcome learning} from \emph{request-time policy execution}. Assuming the serving layer supplies an eligible active model set $A_t$ per request, we formalize policy-layer routing as a \emph{retargetable vector-SLA contextual bandit}. Each request supplies a context and a runtime descriptor $z_t$ carrying both reward weights and outcome thresholds. Only the selected model's outcome vector is logged, so every coordinate that may later be constrained is instrumented in vector feedback while $z_t$ can vary arbitrarily at serving time.

We introduce \textbf{SLA-UCB Router}, which estimates the conditional mean of each logged outcome with a separate ridge regression on shared query--model features. Figure~\ref{fig:workflow} shows how one frozen router can select different models for the same query when only the SLA changes. For each candidate, the router checks lower confidence bounds (LCBs) against floors and upper confidence bounds (UCBs) against caps. Among candidates that pass every check, it selects the model with the highest weighted sum of reward UCBs. If no model qualifies, the router invokes a descriptor-safe baseline or abstains in production.

We make four main contributions:
\begin{itemize}
    \item \textbf{Retargetable Vector-SLA Formulation.} We formalize policy-layer routing as a vector-feedback contextual bandit with runtime descriptors $z_t$ carrying reward weights and thresholds, paired with a target-aware comparator and certified/fallback violation metrics.
    \item \textbf{Decoupled Certification Architecture.} SLA-UCB reuses one trained set of shared-feature per-outcome estimators to serve unseen weights and thresholds zero-shot in $0.33\,$ms on CPU without retraining.
    \item \textbf{Impossibility, Feasibility, and Regret Theory.} We prove a span-based non-identifiability theorem bounding scalar-feedback violation outside $\mathrm{span}\,\mathcal{W}$, with high-probability conditional-mean certification and a retargetable regret decomposition isolating the coverage term $N_\rho(T)$.
    \item \textbf{Empirical Dissection.} Across five-objective, RouterBench, and twelve-model live evaluations, we isolate vector feedback, request-level gating, time-average control (including MESS+ and GreenServ adaptations), and the confidence margin across steady-state, cold-start, and near-boundary regimes.
\end{itemize}

\section{Related Work}

\paragraph{Supervised and bandit LLM routing.}
Supervised routers predict query-level performance from full-information tables, cascades, or meta-selectors \citep{shnitzer2023routing,chen2023frugalgpt,ding2024hybrid,aggarwal2023automix,jiang2023llmblender,lu2023zooter,sakota2023forc,stripelis2024router}, while recent benchmarks and offline routers study quality--cost scaling and routing collapse \citep{hu2024routerbench,huang2025routereval,ong2024routellm,feng2024graphrouter,chen2024routerdc,somerstep2025carrot,pulishetty2025onehead,lai2026routingcollapse}; all assume offline multi-model labels or fixed operating points. Bandit routers learn from selected-action feedback \citep{dai2024c2mabv,poon2025online,panda2025pilot,bao2026orcarouter,tsai2026neuralucbrouter,jafari2026daku,zeng2026metarouter}. Preference-tunable routers such as BaRP and LLM Bandit retarget quality--cost weights at test time \citep{wei2025barp,li2025llmbandit}, but scalarize rewards before learning and cannot certify unseen outcome constraints outside their training span.

\paragraph{SLA-aware serving and online routing.}
Serving systems show that latency depends strongly on batching and scheduling beyond model size \citep{kwon2023pagedattention,zhong2024distserve,agrawal2024sarathiserve,li2024llmservingsurvey}. StageRoute optimizes which models to deploy under fixed average cost and throughput limits \citep{li2025stageroute}, complementing our policy-layer choice over an active set. Closest in online SLA routing, PROTEUS \citep{bhatti2026proteus} adapts to a scalar accuracy target via Lagrangian RL, and MESS+ \citep{woisetschlager2025messplus} couples virtual queues with periodic all-model exploration; both regulate \emph{time-average} compliance rather than per-request feasibility. GreenServ \citep{ziller2026greenserv} combines per-arm scalar accuracy--energy LinUCB with a static task-latency filter, without multi-objective threshold retargeting or confidence certification. Other routers pace a single fixed budget or accuracy target \citep{mei2025omnirouter,tabernermiller2026paretobandit,guo2026routenlp} (Table~\ref{tab:differentiation}).

\paragraph{Constrained contextual bandits.}
SLA-UCB builds on linear contextual bandits \citep{auer2002finite,li2010contextual,chu2011contextual,abbasi2011improved,lattimore2020bandit}, multi-objective bandits \citep{drugan2013designing,tekin2017multi,xu2022pareto,park2025mots}, and constrained bandits \citep{badanidiyuru2014resourceful,agrawal2014bandits,wu2015constrained,kazerouni2017conservative,amani2019linear,khezeli2019safe,nguyen2026banditlp}. Stage-wise constrained linear bandits \citep{pacchiano2024stagewise} enforce per-round confidence constraints for one fixed target known before learning. By decoupling shared vector estimation from request-time descriptor certification, SLA-UCB supports arbitrary unseen weights and thresholds while establishing the exact span barrier separating vector from scalar feedback.

\begin{table*}[t]
\centering
\small
\setlength{\tabcolsep}{3.5pt}
\begin{tabular}{@{}lccccc@{}}
\toprule
Method & Feedback & Per-Req.\ Feas. & $w$-Ret. & $\tau$-Ret. & Theory \\
\midrule
StageRoute \citep{li2025stageroute} & scalar + cost & time-avg. & no & no & regret \\
PROTEUS \citep{bhatti2026proteus} & scalar + acc. & soft (avg.) & no & scalar & --- \\
MESS+ \citep{woisetschlager2025messplus} & sat.+cost (all-arm) & soft (v-queue) & no & scalar & avg.\ SLA \\
GreenServ \citep{ziller2026greenserv} & scalar + lat.\ info & static filter & no & fixed lat. & --- \\
BaRP \citep{wei2025barp} & scalar & none & yes & no & --- \\
PILOT \citep{panda2025pilot} & scalar + cost & budget pace & no & budget & regret \\
LLM Bandit \citep{li2025llmbandit} & scalar & none & yes & no & partial \\
CARROT \citep{somerstep2025carrot} & offline (full-info) & none & yes & plug-in & rate \\
Stage-wise bandits \citep{pacchiano2024stagewise} & rew.\ + fixed constr. & hard (cert.) & no & no & regret \\
\textbf{SLA-UCB (ours)} & \textbf{selected-arm vec.} & \textbf{hard (cert.)} & \textbf{yes} & \textbf{yes (multi)} & \textbf{both} \\
\bottomrule
\end{tabular}
\caption{Comparison with closely related routers and constrained bandits. \emph{Per-Req.\ Feas.}: hard per-request certification vs.\ time-average Lagrangian/virtual-queue control vs.\ static filtering. \emph{$w$- / $\tau$-Ret.}: zero-shot retargeting to unseen weights / thresholds. \emph{Theory}: regret/SLA bounds or scalar impossibility (\emph{both} denotes both).}
\label{tab:differentiation}
\end{table*}

\section{Problem Formulation}

We formalize policy-layer routing as a retargetable vector-SLA contextual bandit. Throughout, ``SLA'' denotes request-level conditional-mean service objectives; for binary compliance indicators (e.g., meeting a $5\,$s deadline), a conditional-mean floor $1{-}\alpha$ coincides with a per-request chance constraint.

\paragraph{Contexts, active sets, and interaction features.}
At round $t \in \{1,\ldots,T\}$, the router observes context $x_t \in \calX$ and an active set $A_t \subseteq \calA$ supplied by the serving layer (availability, rate limits, or StageRoute). Each candidate $a \in A_t$ has feature vector
\begin{equation}
    \phi_t(a) = s^{-1}\big[\,1;\; q(x_t);\; m(a);\; q(x_t)\otimes m(a)\,\big] \in \R^p,
    \label{eq:features}
\end{equation}
where $q(x_t)$ collects query features, $m(a)$ collects model descriptors (including offline priors when available), $q(x_t)\otimes m(a)$ is their Kronecker product, and $s>0$ ensures $\|\phi_t(a)\|_2 \le 1$. Without this interaction block, linear models are additive ($\alpha_j(x_t)+\gamma_j(a)$) and model rankings cannot vary with $x_t$; with it, $\mu_j$ includes the bilinear term $q(x_t)^\top \Theta_j m(a)$.

\paragraph{Selected-action vector feedback.}
Routing request $t$ to $a_t \in A_t$ reveals only the selected model's $D$-dimensional outcome vector $Y_t(a_t) = (Y_{t,1}(a_t),\ldots,Y_{t,D}(a_t))^\top \in [0,1]^D$ covering quality, cost, latency, safety, and reliability. Retargeting is zero-shot across unseen \emph{descriptors} over logged coordinates, not unmeasured objectives. Each coordinate has linear conditional mean
\begin{equation}
    \E\big[Y_{t,j}(a)\mid x_t,a\big] = \mu_j(x_t,a) = \phi_t(a)^\top \theta_j^\star,
    \label{eq:linear-mean}
\end{equation}
with conditionally $\sigma$-sub-Gaussian noise. Beneficial outcomes (higher is better) have means $\mu_j(x_t,a)$, while raw-bad quantities such as dollar cost or latency (lower is better) have natural-unit means $\nu_m(x_t,a)$.

\paragraph{Runtime descriptors, comparator, and metrics.}
Each request supplies a serving descriptor $z_t = (w_t, \tau_t, \bar{\tau}_t, \calJ_t, \calI_t)$, where $\calJ_t \subseteq \{1,\ldots,D\}$ indexes reward coordinates with weights $w_t \ge 0$, and $\calI_t = (\calG_t, \calB_t)$ partitions constrained coordinates into beneficial floors $j \in \calG_t$ ($\tau_{t,j}$) and raw-bad ceilings $m \in \calB_t$ ($\bar{\tau}_{t,m}$). The true feasible set is
\begin{equation}
    \calF_t(\tau_t) =
    \left\{a \in A_t :
    \begin{array}{l}
    \mu_j(x_t,a) \ge \tau_{t,j},\quad \forall j \in \calG_t,\\
    \nu_m(x_t,a) \le \bar{\tau}_{t,m},\quad \forall m \in \calB_t
    \end{array}
    \right\}.
    \label{eq:true-feasible}
\end{equation}
Tightening floors to $\tau_{t,j}+\rho$ and ceilings to $\bar{\tau}_{t,m}-\rho$ ($\rho>0$) defines the strictly feasible set $\calF_t^\rho(\tau_t)$ and target rounds $\mathcal{T}_\rho = \{t \le T : \calF_t^\rho(\tau_t) \neq \emptyset\}$. With utility $u_t(a) = w_t^\top \mu_{\calJ_t}(x_t,a)$ (raw-bad reward coordinates oriented as larger-is-better), the target-aware comparator $a_t^\star \in \arg\max_{a \in \calF_t^\rho(\tau_t)} u_t(a)$ defines cumulative regret
\begin{equation}
    \Reg_T = \sum_{t \in \mathcal{T}_\rho} \big[u_t(a_t^\star) - u_t(a_t)\big],
    \label{eq:regret}
\end{equation}
reported as time-averaged regret $\Reg_T / |\mathcal{T}_\rho|$. Because infeasible actions can artificially lower regret, regret is always evaluated jointly with compliance. We distinguish cumulative violation \emph{magnitude}, $\sum_{t=1}^T [\tau_{t,j} - \mu_j(x_t,a_t)]_+$ (and $\sum_t [\nu_m(x_t,a_t) - \bar{\tau}_{t,m}]_+$), from per-request violation \emph{incidence (rate)}, $\frac{1}{T}\sum_{t=1}^T \ind\{\mu_j(x_t,a_t) < \tau_{t,j}\}$. Controlled studies evaluate incidence against true means $\mu_j$, while the single-call live study measures realized deadline misses $\ind\{Y_{t,j}(a_t) < \tau_{t,j}\}$ alongside cross-fitted group proxies. On the held-out floor, overall violation rate (\emph{all-UV}, or \emph{UViol}) decomposes into certified-round (\emph{cert-UV}), fallback-round (\emph{fb-UV}), and no-certification (\emph{no-cert}) rates:
\begin{equation}
    \text{all-UV} = (1 - \text{no-cert})\cdot\text{cert-UV} + \text{no-cert}\cdot\text{fb-UV}.
    \label{eq:uv-decomp}
\end{equation}

\section{Method and Theoretical Guarantees}

\subsection{SLA-UCB Router}

SLA-UCB Router (Algorithm~\ref{alg:sla-ucb}) maintains one regularized linear estimator ($\lambda > 0$) per logged coordinate over the shared design matrix $V_t$:
\begin{align}
    V_t &= \lambda I + \sum_{s < t} \phi_s(a_s)\phi_s(a_s)^\top, \label{eq:ridge-v}\\
    \hat{\theta}_{j,t} &= V_t^{-1}\sum_{s < t} \phi_s(a_s) Y_{s,j}(a_s). \label{eq:ridge-theta}
\end{align}
Sharing $V_t^{-1}$ across all $D$ heads yields $O(p^2)$ Sherman--Morrison updates and $O(KDp^2)$ scoring per round ($|A_t| \le K$). For each candidate $a \in A_t$ and coordinate $j$, SLA-UCB computes mean $\hat{\mu}_{j,t}(a) = \phi_t(a)^\top \hat{\theta}_{j,t}$, radius $b_{j,t}(a) = \beta_{j,t}\|\phi_t(a)\|_{V_t^{-1}}$, and confidence bounds
\begin{equation}
    U_{j,t}(a) = \hat{\mu}_{j,t}(a) + b_{j,t}(a),\qquad
    L_{j,t}(a) = \hat{\mu}_{j,t}(a) - b_{j,t}(a).
    \label{eq:bounds}
\end{equation}
Because these estimators depend solely on logged vector feedback, changing $z_t$ alters only the serving-time decision rule.

\paragraph{Conservative certification, optimistic selection, and fallback.}
Given $z_t$, SLA-UCB enforces direction-consistent one-sided certification: beneficial floors $j \in \calG_t$ require $L_{j,t}(a) \ge \tau_{t,j}$, while raw-bad ceilings $m \in \calB_t$ require $U^{\mathrm{raw}}_{m,t}(a) \le \bar{\tau}_{t,m}$ (preventing uncertain models from appearing fast or cheap via an optimistic lower bound). The certified set is
\begin{equation}
    \widehat{\calF}_t(\tau_t) =
    \left\{a \in A_t :
    \begin{array}{l}
    L_{j,t}(a) \ge \tau_{t,j},\ \forall j \in \calG_t,\\
    U^{\mathrm{raw}}_{m,t}(a) \le \bar{\tau}_{t,m},\ \forall m \in \calB_t
    \end{array}
    \right\}.
    \label{eq:certified-feasible}
\end{equation}
When $\widehat{\calF}_t(\tau_t) \neq \emptyset$, SLA-UCB maximizes optimistic requested utility:
\begin{equation}
    a_t \in \arg\max_{a \in \widehat{\calF}_t(\tau_t)} w_t^\top U_{\calJ_t,t}(a).
    \label{eq:ucb-selection}
\end{equation}
When $\widehat{\calF}_t(\tau_t) = \emptyset$, the architecture supports two explicit fallback modes. In \emph{certified production mode}, the router abstains or invokes a known descriptor-safe baseline $a_{\mathrm{safe}}(x_t,z_t)$, preserving end-to-end feasibility at an availability cost equal to \emph{no-cert}. In \emph{best-effort fallback} (used in benchmark evaluations requiring a response on every round), it selects the model minimizing total conservative violation:
\begin{align}
    a_t \in \arg\min_{a \in A_t} \Big(&\sum_{j \in \calG_t}[\tau_{t,j} - L_{j,t}(a)]_+ \nonumber\\
    &+ \sum_{m \in \calB_t}[U^{\mathrm{raw}}_{m,t}(a) - \bar{\tau}_{t,m}]_+\Big).
    \label{eq:min-viol-fallback}
\end{align}
Because Eq.~\eqref{eq:min-viol-fallback} is not certified safe, we report \emph{cert-UV}, \emph{fb-UV}, and \emph{no-cert} alongside \emph{all-UV}. For comparison against time-average control, we also evaluate a soft primal--dual controller penalizing constraint residuals via dual weights $\xi_{t+1} = [\xi_t + \eta \hat{g}_t(a_t)]_+$.

\begin{algorithm}[t]
\caption{SLA-UCB Router}
\label{alg:sla-ucb}
\begin{algorithmic}[1]
\STATE Initialize $V_1 = \lambda I$ and $\hat{\theta}_{j,1} = 0$ (or offline warm-start statistics) for all $j \in \{1,\ldots,D\}$.
\FOR{$t = 1,\ldots,T$}
    \STATE Observe $x_t$, active set $A_t$, and target $z_t = (w_t,\tau_t,\bar{\tau}_t,\calJ_t,\calI_t)$.
    \STATE Compute $\hat{\mu}_{j,t}(a), U_{j,t}(a), L_{j,t}(a)$ via Eq.~\eqref{eq:bounds} ($\forall a \in A_t, j$).
    \STATE Build certified feasible set $\widehat{\calF}_t(\tau_t)$ via Eq.~\eqref{eq:certified-feasible}.
    \IF{$\widehat{\calF}_t(\tau_t) \neq \emptyset$}
        \STATE Select $a_t = \arg\max_{a \in \widehat{\calF}_t(\tau_t)} w_t^\top U_{\calJ_t,t}(a)$.
    \ELSE
        \STATE Run safe baseline $a_{\mathrm{safe}}(x_t,z_t)$ / abstain (or Eq.~\eqref{eq:min-viol-fallback}).
    \ENDIF
    \STATE Route to $a_t$ and observe vector feedback $Y_t(a_t)$.
    \STATE If online updates enabled, update $V_{t+1}$ and all $\hat{\theta}_{j,t+1}$.
\ENDFOR
\end{algorithmic}
\end{algorithm}

\subsection{Deployment Lifecycle and Model Eligibility}

The router uses logged evaluations to set $(V_1,\hat{\theta}_{j,1})$ during \emph{offline initialization}. During \emph{online bandit training}, it updates its estimates from the selected model's outcome vector $Y_t(a_t)$. For \emph{frozen zero-shot retargeting} (Figure~\ref{fig:workflow}), the router reuses the same estimates and applies each new descriptor at decision time. In \emph{online adaptation}, it continues to update the estimates as descriptors change. When the serving layer adds a new model $a_{\mathrm{new}}$ to $A_t$, hard-SLA certification requires shared model features $m(a_{\mathrm{new}})$ linking it to prior models, offline shadow certification, or bounded opt-in exploration outside hard-SLA traffic. Without one of these paths, any zero-violation policy can incur linear regret against an oracle knowing $a_{\mathrm{new}}$ is optimal (Appendix~\ref{app:proofs}).

\subsection{Theoretical Guarantees}

We establish three theoretical results explaining why vector feedback is necessary, why certified selections are feasible, and when retargetable regret vanishes. Complete proofs, a full-rank converse, and a bounded-misspecification extension inflating $\beta_t$ by an explicit bias term $\epsilon_j$ appear in Appendix~\ref{app:proofs}.

\begin{proposition}[Scalar-feedback non-identifiability]
\label{prop:scalar-nonidentifiability}
Fix $\Delta \in (0,1]$ and any set $\mathcal{W} \subset \R^D$ of training weights. Suppose a held-out floor constrains coordinate $j$ whose basis vector $e_j$ lies at distance $d_j = \mathrm{dist}(e_j, \mathrm{span}\,\mathcal{W}) > 0$ from $\mathrm{span}\,\mathcal{W}$. There exist two vector-outcome environments $E_1, E_2$ inducing identical scalar feedback distributions $w^\top Y_t(a_t)$ for every history and $w \in \mathcal{W}$, yet a held-out floor on coordinate $j$ reverses which action is feasible in $E_1$ versus $E_2$ with feasibility margins separated by $\Delta d_j$. Any router consuming only scalar feedback $\{w^\top Y : w \in \mathcal{W}\}$ incurs expected held-out violation at least $\Delta d_j / 2$ in at least one of $E_1, E_2$.
\end{proposition}

Thus training over diverse quality--cost weights leaves $d_j = 1$ for every unrewarded coordinate (latency, safety, reliability): the effective rank of $\mathcal{W}$, not the number of scalarizations, governs certifiability. Conversely, when $\mathrm{span}\,\mathcal{W} = \R^D$, mean vectors are identifiable from labeled scalarizations.

\begin{assumption}[Fixed-feature vector bandit model]
\label{assump:model}
For every coordinate, the conditional mean is linear in $\phi_t(a)$ with $\|\theta_j^\star\|_2 \le S$, $\|\phi_t(a)\|_2 \le L$, and conditionally $\sigma$-sub-Gaussian noise. Active sets $A_t$ ($|A_t| \le K$) and descriptors $z_t$ ($\|w_t\|_1 \le W_1$) are predictable from past history, with rewards in $[0,1]$.
\end{assumption}

\begin{assumption}[Safe fallback]
\label{assump:fallback}
When $\widehat{\calF}_t(\tau_t) = \emptyset$, the production mode abstains or executes a descriptor-safe baseline whose conditional means satisfy Eq.~\eqref{eq:true-feasible}.
\end{assumption}

\begin{lemma}[Confidence validity and certified soundness]
\label{lem:certification}
Under Assumption~\ref{assump:model}, with
\begin{equation}
    \beta_t = \sigma\sqrt{2\log\frac{D\det(V_t)^{1/2}}{\delta\lambda^{p/2}}} + \sqrt{\lambda}S,
    \label{eq:beta}
\end{equation}
the event $|\hat{\mu}_{j,t}(a) - \mu_j(x_t,a)| \le \beta_t\|\phi_t(a)\|_{V_t^{-1}}$ holds uniformly over all rounds $t$, candidates $a \in A_t$, and all $D$ coordinates (including raw-bad means $\nu_m$) with probability at least $1-\delta$. On this event, every certified action $a \in \widehat{\calF}_t(\tau_t)$ satisfies Eq.~\eqref{eq:true-feasible}.
\end{lemma}

\begin{corollary}[End-to-end feasibility]
\label{cor:end-to-end}
Under Assumptions~\ref{assump:model}--\ref{assump:fallback}, on the $1-\delta$ event of Lemma~\ref{lem:certification}, every round in production mode satisfies the active conditional-mean SLA (certified selections via Lemma~\ref{lem:certification}, fallback rounds via Assumption~\ref{assump:fallback}).
\end{corollary}

\begin{lemma}[Strict feasibility implies certifiability]
\label{lem:strict-certifiable}
Fix $\rho > 0$. On the confidence event of Lemma~\ref{lem:certification}, if $a \in \calF_t^\rho(\tau_t)$ and every constrained coordinate satisfies $b_{j,t}(a) \le \rho/2$, then $a \in \widehat{\calF}_t(\tau_t)$ (since $L_{j,t}(a) \ge \mu_j(x_t,a) - 2 b_{j,t}(a) \ge \tau_{t,j}$, and symmetrically for ceilings).
\end{lemma}

\begin{theorem}[Retargetable regret decomposition]
\label{thm:certified-retargeting}
Let $a_t^\star$ be the $\rho$-strict comparator and $N_\rho(T) = \sum_{t \in \mathcal{T}_\rho} \ind\{a_t^\star \notin \widehat{\calF}_t(\tau_t)\}$ count target rounds where $a_t^\star$ is not yet certified. Under Assumptions~\ref{assump:model}--\ref{assump:fallback}, with probability at least $1-\delta$,
\begin{align}
    \Reg_T &\le 2W_1\beta_T\sum_{t=1}^{T}\|\phi_t(a_t)\|_{V_t^{-1}} + W_1 N_\rho(T) \nonumber\\
    &= \widetilde{O}\big(W_1 p\sqrt{T}\big) + W_1 N_\rho(T).
    \label{eq:regret-bound}
\end{align}
The bound is uniform over adaptive descriptors $z_t$ because the ellipsoid controls vector means before any descriptor rule is applied.
\end{theorem}

\begin{corollary}[Coverage conditions for sublinear regret]
\label{cor:pure-regret}
If warm start, shared features, or exploration drives every relevant radius for $a_t^\star$ below $\rho/2$ after burn-in $T_0$, then $N_\rho(T) \le T_0$ and $\Reg_T = \widetilde{O}(W_1 p\sqrt{T}) + W_1 T_0$ (with $T_0 = O(\beta_T^2 L^2 / (\kappa \rho^2))$ under persistent excitation $\lambda_{\min}(V_t) \ge \lambda + \kappa t$). Average regret vanishes whenever $N_\rho(T) = o(T)$.
\end{corollary}

\paragraph{Endogenous coverage without warm start.}
In an exact-linear zero-warm-start study ($20$ seeds $\times 20{,}000$ rounds using Eq.~\eqref{eq:beta}, Appendix~\ref{app:extra-exp}), a fixed safe arm leaves $N_\rho(T)/T = 1.000$ ($\lambda_{\min}(V_t) = 0.05$) because one arm spans at most $\dim(q){+}1$ dimensions of the Kronecker space; adding $O(\sqrt{T})$ rank-deficient shadow calls (${\sim}547$ calls) still leaves $N_\rho(T)/T = 1.000$. Conversely, a context-varying safe policy spanning the feature space ($\lambda_{\min}(V_t) = 9.04$, $0$ extra calls) or full-rank decaying shadow exploration ($\epsilon_t = \min(1,2/\sqrt{t})$, $\lambda_{\min}(V_t) = 91.4$, ${\sim}547$ non-hard-SLA calls) cuts $N_\rho(T)/T$ to $0.0070$ and $0.0025$, showing that subspace coverage, rather than exploration budget alone, governs $N_\rho(T)$.

\section{Experiments}

We evaluate SLA-UCB on a controlled five-objective benchmark, twelve live LLMs, and RouterBench \citep{hu2024routerbench} ($\lambda=0.05$ throughout; ``-style'' denotes mechanism-representative adaptations over shared features and datasets).

\subsection{Controlled Multi-Objective Retargeting}
\label{sec:multiobjective-exp}

\paragraph{Setup.}
We build a five-objective environment ($11$ models, $1{,}200$ contexts) with query-dependent quality, cost, and latency (decoupled from model size by serving efficiency), plus model-level safety and reliability weakly related to size. Routers receive $40$ warm observations per model and $3{,}000$ training rounds on three quality--cost descriptors (never rewarding or constraining safety or reliability, while vector routers log all five coordinates), then evaluate on two held-out descriptors: \emph{low-latency-regulated} (latency ceiling $0.62$, held-out safety floor $0.72$) and \emph{cost-first-reliable} (held-out reliability floor $0.70$). The main protocol evaluates $3{,}000$ \emph{frozen} rounds over $10$ seeds ($\beta=0.10$); an online protocol runs $8{,}000$ rounds with updates.

\paragraph{Vector feedback, gating, and weight retargeting.}
A $2\times 2$ ablation factors feedback (\emph{scalar} vs.\ \emph{vector}) and reward weights (\emph{fixed} vs.\ \emph{retargeted}): \emph{Scalar-noRT}, \emph{BaRP-style}, \emph{Constr.-scalar} (fixed-target vector gating, corresponding to fixed-constraint stage-wise bandits \citep{pacchiano2024stagewise}), and \textbf{SLA-UCB}, plus \emph{No-cert} (ungated vector), \emph{Mean-gate} ($\beta=0$ gate), and \emph{Oracle}.

\begin{figure}[t]
\centering
\includegraphics[width=\columnwidth]{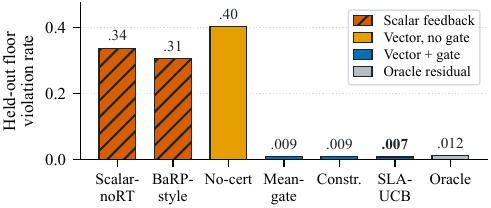}
\caption{Held-out floor violation rate averaged over both evaluation descriptors (frozen setting). Scalar and ungated routers violate the unseen floor $30$--$40\times$ more often than gated vector routers.}
\label{fig:wedge}
\end{figure}

Table~\ref{tab:mo-ablation} and Figure~\ref{fig:wedge} bear out Proposition~\ref{prop:scalar-nonidentifiability}: scalar routers violate the held-out floor on $30.7$--$33.8\%$ of rounds versus $0.7$--$0.9\%$ for gated vector routers (at the oracle's $1.2\%$ infeasibility residual). Vector feedback without gating (\emph{No-cert}) violates $40.4\%$ of rounds, confirming that estimates must gate selection. Among gated vector routers, retargeting weights halves regret ($0.052 \to 0.025$) at the same floor control, with SLA-UCB routing without fallback on $91$--$97\%$ of rounds (all vector-vs.-scalar \emph{UViol} gaps exceed $2\,$SE).

\begin{table}[t]
\centering
\small
\setlength{\tabcolsep}{3.0pt}
\begin{tabular}{@{}lcccc@{}}
\toprule
Method & Reg. & Viol. & UViol & Qual. \\
\midrule
Scalar-noRT (sc.) & .037\,(.004) & .451\,(.039) & .338\,(.047) & .653 \\
BaRP-style (sc., $w$) & .035\,(.004) & .524\,(.046) & .307\,(.059) & .619 \\
Constr.-scalar (vec.) & .052\,(.005) & .079\,(.018) & .009\,(.004) & .636 \\
\textbf{SLA-UCB (vec., $w$)} & \textbf{.025}\,(.004) & .100\,(.016) & \textbf{.007}\,(.004) & .606 \\
\bottomrule
\end{tabular}
\caption{$2\times 2$ frozen ablation over both held-out descriptors ($10$ seeds; SE in parentheses; sc./vec.\ = scalar/vector feedback, $w$ = weight retargeting). \emph{UViol} is held-out floor violation (safety $\ge 0.72$, reliability $\ge 0.70$; oracle residual $0.012$).}
\label{tab:mo-ablation}
\end{table}

\paragraph{Per-request gating versus time-average control and predecessors.}
Over $8{,}000$ online rounds, Table~\ref{tab:online-all} compares SLA-UCB against an online primal--dual controller (\emph{PROTEUS-style}), a virtual-queue \emph{MESS+-style} cost-proxy adaptation ($V \in \{1,10\}$, keeping $\min(1,t^{-1/4})$ all-model exploration), and a \emph{GreenServ-style} cost-proxy adaptation (scalar LinUCB with a static task-latency filter). On synthetic unseen floors, both time-average controllers satisfy the \emph{mean} floor (bold entries) yet violate $19.0$--$41.9\%$ (primal--dual) and $23.4$--$24.8\%$ (MESS+-style) of individual requests; sweeping $\eta \in [0.05,10]$ never brings primal--dual below $33\%$ on safety or $19\%$ on reliability (Appendix~\ref{app:extra-exp}). GreenServ-style filters only latency and violates $44.3\%$/$22.5\%$ on unseen safety/reliability floors, whereas SLA-UCB holds $1.0\%$/$0.5\%$ using $1.0$ feedback cell/request (vs.\ $2.3$--$2.4\times$ for MESS+-style). On the live online fixed-deadline slice, GreenServ-style matches SLA-UCB ($21.8\%$ vs.\ $21.6\%$; paired 95\% CI $[-4.9,+5.2]\,$pp), while MESS+-style tracks the $70\%$ time average ($27.7$--$30.0\%$ misses) at $2.4\times$ feedback cells and $2.8\times$ total replayed cost ($\$0.00073$ vs.\ $\$0.00026$ selected).

\begin{table*}[t]
\centering
\small
\setlength{\tabcolsep}{4.8pt}
\begin{tabular}{@{}lccccccccc@{}}
\toprule
 & \multicolumn{2}{c}{Synth.\ Safety ($\ge 0.72$)} & \multicolumn{2}{c}{Synth.\ Reliab.\ ($\ge 0.70$)} & \multicolumn{3}{c}{Live On-Time ($\ge 0.70$, online)} & \\
\cmidrule(lr){2-3}\cmidrule(lr){4-5}\cmidrule(lr){6-8}
Online Method & UViol & Mean & UViol & Mean & Miss & On-time & Reg. & Cells/req \\
\midrule
Scalar-noRT & 41.5\% & .744 & 22.9\% & .773 & 39.7\% & 60.3\% & .017 & 1.0 \\
GreenServ-style (cost proxy) & 44.3\% & .747 & 22.5\% & .774 & 21.8\% & 78.2\% & .020 & 1.0 \\
Primal--dual (PROTEUS-style) & 41.9\% & \textbf{.741} & 19.0\% & \textbf{.785} & --- & --- & --- & 1.0 \\
MESS+-style ($V{=}1$, cost proxy) & 23.9\% & \textbf{.761} & 24.2\% & \textbf{.782} & 27.7\% & 72.3\% & .056 & 2.3 / 2.4 \\
MESS+-style ($V{=}10$, cost proxy) & 23.4\% & \textbf{.761} & 24.8\% & \textbf{.778} & 30.0\% & 70.0\% & .056 & 2.3 / 2.4 \\
Mean-gate ($\beta{=}0$ gate) & 1.0\% & .810 & 2.1\% & .810 & 21.2\% & 78.8\% & .026 & 1.0 \\
\textbf{SLA-UCB (ours)} & \textbf{1.0\%} & .821 & \textbf{0.5\%} & .816 & 21.6\% & 78.4\% & .026 & 1.0 \\
\bottomrule
\end{tabular}
\caption{Online evaluation ($8{,}000$ rounds with updates, $10$ seeds). Bold means show that primal--dual and MESS+-style meet \emph{time-average} targets while violating $19$--$42\%$ of individual requests. GreenServ-style matches SLA-UCB under a fixed live deadline but lacks unseen safety/reliability retargeting. \emph{Cells/req}: feedback cells per request (synthetic / live).}
\label{tab:online-all}
\end{table*}

\subsection{Role of the Confidence Margin}
\label{sec:margin-role}

\begin{figure*}[t]
\centering
\includegraphics[width=\textwidth]{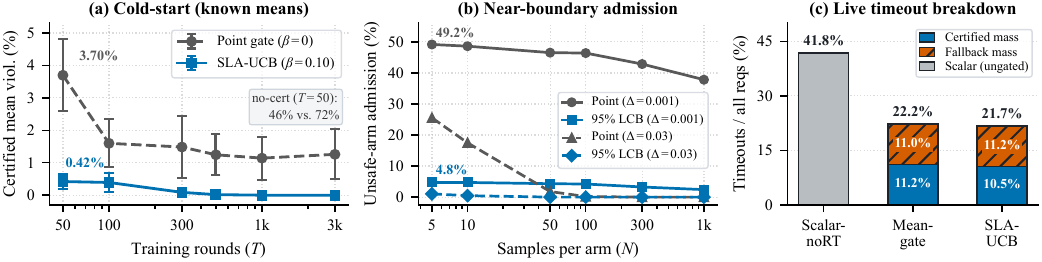}
\caption{Dissecting the confidence margin and live timeouts. (a)~Synthetic cold start ($5$ warm observations/model, $10$ seeds, $\pm 1\,$SE): $\beta{=}0.10$ cuts certified mean violations $9$--$17\times$ at higher abstention (\emph{no-cert}). (b)~Two-arm near-boundary test ($\sigma{=}0.1$): 95\% LCB reduces unsafe-arm admission $10$--$25\times$. (c)~Live 12-model timeout mass: fallback rounds cause $51.6\%$ ($11.2\,$pp) of SLA-UCB's $21.7\%$ misses, leaving $10.5\,$pp under abstention.}
\label{fig:margin-role}
\end{figure*}

In steady state after $3{,}000$--$4{,}000$ rounds, ridge estimates stabilize and \emph{Mean-gate} ($\beta=0$) nearly matches SLA-UCB on combined \emph{all-UV} (Figure~\ref{fig:wedge}). Where estimation uncertainty remains active, namely cold start and near-boundary candidates, the confidence margin $\beta > 0$ directly governs certified risk (Figure~\ref{fig:margin-role}(a)--(b)).

Starting from $5$ warm observations per model in the synthetic environment (known conditional means), setting $\beta = 0.10$ cuts certified-round conditional-mean violation (\emph{cert-UV}) relative to point gating ($\beta = 0$) from $3.70\%$ to $0.42\%$ at $T{=}50$ (paired diff.\ $-3.28\,$pp, 95\% CI $[-5.85,-0.70]\,$pp), $1.48\%$ to $0.09\%$ at $T{=}300$, and $1.26\%$ to $0.00\%$ at $T{=}3{,}000$ (Figure~\ref{fig:margin-role}(a)). This trades availability (\emph{no-cert} rises $46.4\% \to 71.5\%$ at $T{=}50$ and $23.3\% \to 41.8\%$ at $T{=}300$): under non-safe fallback \emph{all-UV} does not drop, whereas under abstention certified violation mass falls from $1.97\%$ to $0.05\%$ at $T{=}50$. In a two-arm Gaussian near-boundary test ($\sigma{=}0.1$, $20{,}000$ replicates, higher-utility unsafe arm $\Delta \in \{0.001,0.03\}$ below $0.70$; Figure~\ref{fig:margin-role}(b)), symmetric noise causes point gating to admit the unsafe arm on $49.2\%$ ($\Delta{=}0.001$) and $25.6\%$ ($\Delta{=}0.03$) of trials at $N{=}5$, while a 95\% one-sided LCB cuts false admissions $10$--$25\times$ to $4.8\%$ and $1.1\%$ (trading $26.7\%$ abstention at $N{=}5$, vanishing by $N{=}50$).

\subsection{Live Twelve-Model Study and System Overhead}
\label{sec:real-exp}

\paragraph{Setup.}
We collect a measured matrix of $12$ commercial-gateway LLMs (GPT-4.1, Claude Sonnet/Haiku 4.5, GPT-4o-mini, GPT-3.5-turbo, DeepSeek-V3.2, three Qwen3 sizes, two Llama-70B models, GLM-4-Air) across $1{,}833$ complete prompts spanning GSM8K \citep{cobbe2021gsm8k}, ARC \citep{clark2018arc}, JSON formatting, and AdvBench \citep{zou2023universal}. Quality (exact/gold match or GPT-4.1-mini judge \citep{zheng2023judging}), list-price cost, end-to-end latency, and first-attempt reliability are measured on every retained cell; safety is judged on AdvBench and audited on a $5\%$ benign subset. Each seed initializes with $100$ observations/model, trains $4{,}000$ rounds constraining only quality and cost, and evaluates frozen over $4{,}000$ rounds ($10$ seeds, $p=36$, $\beta=0.08$, cost $\beta=5{\times}10^{-5}$) under a held-out chance target $\Pr(\text{latency} \le 5\text{s} \mid x,a) \ge 0.70$.

\paragraph{On-time separation and certified/fallback breakdown.}
Latency decouples from quality and price: the highest-quality model meets $5\,$s on $61\%$ of prompts, the cheapest on $36\%$, and the fastest ($80\%$) is neither. Table~\ref{tab:realmo} and Figure~\ref{fig:margin-role}(c) show that scalar routers miss $5\,$s on $41.8$--$42.5\%$ of requests, whereas SLA-UCB cuts overall misses to $21.7\%$ (matching Mean-gate's $22.2\%$; paired \emph{cert-UV} diff.\ $-0.62\,$pp, 95\% CI $[-2.29,+1.04]\,$pp). Two points clarify the $21.7\%$ miss rate. First, $\Pr(\text{lat}\le 5\text{s} \mid x,a) \ge 0.70$ permits up to $30\%$ late calls even for feasible arms, so single-call miss rate is not a direct conditional-probability violation rate. Second, $51.6\%$ ($2{,}230/4{,}320$ pooled timeouts) arise on uncertified fallbacks (\emph{no-cert} $=29.7\%$, \emph{fb-UV} $=38.3\%$); on certified rounds, SLA-UCB cuts timeouts $2.6\times$ to $14.9\%$ ($85.1\%$ on-time vs.\ the $70\%$ target), leaving $10.5\%$ timeout mass under abstention ($70.3\%$ availability). The separation widens at a $3\,$s deadline and vanishes at $8\,$s once non-binding (Appendix~\ref{app:extra-exp}).

\begin{table}[t]
\centering
\small
\setlength{\tabcolsep}{3.0pt}
\begin{tabular}{@{}lccccc@{}}
\toprule
Method & all-UV & cert-UV & fb-UV & NoCert & Qual. \\
\midrule
Oracle & .039\,(.002) & .000 & .903 & .044 & .990 \\
\textbf{SLA-UCB} & \textbf{.217}\,(.008) & \textbf{.149} & .383 & .297 & .954 \\
Mean-gate & .222\,(.007) & .155 & .398 & .287 & .952 \\
Constr.-scalar & .221\,(.007) & .155 & .390 & .292 & .954 \\
No-cert & .370\,(.031) & --- & --- & .000 & .966 \\
BaRP-style & .425\,(.019) & --- & --- & .000 & .966 \\
Scalar-noRT & .418\,(.014) & --- & --- & .000 & .967 \\
\bottomrule
\end{tabular}
\caption{Live 12-model frozen evaluation on $\Pr(\text{lat}\le 5\text{s})\ge 0.70$ ($10$ seeds; SE in parentheses). \emph{all-UV} is realized miss rate decomposed via Eq.~\eqref{eq:uv-decomp}; certified rounds reach $85.1\%$ on-time ($14.9\%$ misses).}
\label{tab:realmo}
\end{table}

\paragraph{Group checks and conformal calibration.}
Because each cell is one call, $p^\star(x,a)$ is unobserved; we run two non-parametric checks (Appendix~\ref{app:extra-exp}). Over the $4{,}320$ pooled timeouts, 5-fold cross-fitted task$\times$length-bin Clopper--Pearson checks classify $51.6\%$ as fallbacks, $32.9\%$ as certified choices with group lower bound $\ge 0.70$, $15.5\%$ as unresolved, and $0.0\%$ with upper bound $< 0.70$; on a prompt-disjoint split without priors, SLA-UCB cuts group-proxy \emph{cert-UV} from $19.2\%$ (Mean-gate) to $16.7\%$. Per-model split-conformal calibration on disjoint splits tracks nominal $80/90/95\%$ empirical coverage ($80.8\%/90.4\%/94.8\%$), lowering \emph{cert-UV} to $9.3\%/7.6\%/7.6\%$ at $42.6$--$48.7\%$ abstention, while simultaneous all-candidate calibration abstains $100\%$.

\paragraph{Zero-shot retargeting.}
Figure~\ref{fig:workflow} compares two SLAs for \texttt{arc\_e\_0681}. Both use the same quality floor ($0.40$), cost cap ($\$0.0015$), and weights on quality and cost ($0.8$ and $0.2$). The first SLA requires at least a $70\%$ chance of responding within $5\,$s. SLA-UCB certifies 10 of 12 models, including GPT-3.5 Turbo and Claude Sonnet 4.5 (on-time LCBs of $0.966$ and $0.869$, respectively). GPT-3.5 Turbo ranks first by weighted UCB. In the interface demo, a safety floor of $0.99$ replaces the deadline requirement. The safety LCB for GPT-3.5 Turbo falls short at $0.984$. Only Claude Sonnet 4.5 qualifies, with an LCB of $0.995$. Table~\ref{tab:trace-full} reports all three descriptors, including the batch setting.

\paragraph{RouterBench and CPU latency.}
Because safety and reliability are near-saturated on the live pool, RouterBench \citep{hu2024routerbench} with injected ground truth exercises those floors, cutting \emph{UViol} from $70.8\%/88.0\%$ (scalar) to $5.3\%/2.9\%$. A staged-release quality--cost replay confirms zero-shot budget retargeting from $\$0.001$ to $\$0.0005/\$0.002$ ($99.1\% \to 3.2\%$ and $49.6\% \to 8.6\%$ violation, matching per-budget retraining in quality $0.581$ vs.\ $0.579$). On one Intel i5-14600KF CPU thread ($K{=}12, D{=}5, p{=}36$, $10{,}000$ Python calls), selection ($0.275\,$ms) plus five-head Sherman--Morrison updates ($0.058\,$ms) totals $0.333\,$ms mean ($0.572\,$ms P99), or $0.007\%$ of a $5\,$s SLA excluding network and LLM inference.

\section{Conclusion and Limitations}

We formulated policy-layer LLM routing as a retargetable vector-SLA contextual bandit and introduced SLA-UCB Router, decoupling per-outcome estimation from request-time certification. Theory establishes a span barrier for scalar feedback alongside high-probability feasibility and coverage-aware regret bounds; experiments show vector feedback with request-level gating drives the primary gains over scalar and time-average baselines, while the confidence margin governs cold-start and near-boundary risk at $0.33\,$ms CPU overhead.

\paragraph{Boundaries of validity.}
Four boundaries scope these guarantees: (1)~certificates govern conditional means (binary per-request chance constraints) with probability $1{-}\delta$, not deterministic per-call outcomes or p95/p99 tails; (2)~end-to-end feasibility needs a safe fallback or abstention path (Assumption~\ref{assump:fallback}), whereas best-effort fallbacks trade guarantees for availability and require monitoring \emph{no-cert} and \emph{fb-UV}; (3)~Lemma~\ref{lem:certification} assumes stationary linear means, leaving non-stationary drift open; and (4)~our live matrix logs one call per prompt--model pair ($5\%$ benign safety audit) with near-saturated API safety/reliability, motivating multi-call latency panels and broader safety pools.

\onecolumn
\begin{multicols}{2}

\end{multicols}

\twocolumn
\raggedbottom
\linespread{1.0}\selectfont
\appendix

\section{Complete Proofs and Theoretical Extensions}
\label{app:proofs}

\subsection{Proof of Proposition~\ref{prop:scalar-nonidentifiability}}
Write $e_j = u + v$ with $u \in \mathrm{span}\,\mathcal{W}$ and $v \perp \mathrm{span}\,\mathcal{W}$, so that $\|v\|_2 = d_j > 0$, and let $\hat{v} = v / \|v\|_2$. Fix base mean vector $m = (1/2,\ldots,1/2)^\top \in [0,1]^D$ and two actions $a, b$. In environment $E_1$, set $\mu(a) = m + (\Delta/2)\hat{v}$ and $\mu(b) = m - (\Delta/2)\hat{v}$; in $E_2$, swap $\mu(a)$ and $\mu(b)$. Since $\|(\Delta/2)\hat{v}\|_\infty \le 1/2$, all means lie in $[0,1]^D$. Let observation noise be supported on $\mathrm{span}\,\mathcal{W}$ with a common law across both environments. For every $w \in \mathcal{W}$, $w^\top \hat{v} = 0$, so $w^\top \mu(a) = w^\top m = w^\top \mu(b)$ in both environments. Thus the scalar feedback $w^\top Y_t(a_t)$ has identical law in $E_1$ and $E_2$ for every history and $w \in \mathcal{W}$, forcing any scalar-feedback router (including adaptively exploring ones) to induce the same action distribution in both environments.

On coordinate $j$, $e_j^\top(\mu(a) - \mu(b)) = \Delta e_j^\top \hat{v} = \Delta \|v\|_2 = \Delta d_j$ in $E_1$, with reversed sign in $E_2$. Imposing held-out floor $\tau_j = e_j^\top m + (\Delta/2) d_j$ makes only $a$ feasible in $E_1$ (playing $b$ incurs violation $\Delta d_j$) and only $b$ feasible in $E_2$. If the common policy selects $a$ with probability $q$, expected held-out violation is $(1-q)\Delta d_j$ in $E_1$ and $q\Delta d_j$ in $E_2$; since these sum to $\Delta d_j$, at least one environment incurs expected violation at least $\Delta d_j / 2$. When every $w \in \mathcal{W}$ puts zero weight on coordinate $j$, $v = e_j$ and $d_j = 1$. \hfill$\square$

\subsection{Full-Rank Positive Counterpart}
\begin{proposition}[Full-rank identifiability]
\label{prop:full-rank}
If $\mathrm{span}\,\mathcal{W} = \R^D$, then the map $\mu \mapsto (w^\top \mu)_{w \in \mathcal{W}}$ is injective: every coordinate conditional mean, and thus feasibility under any threshold, is identifiable from labeled scalarizations.
\end{proposition}
\noindent\emph{Proof.} Choose $D$ linearly independent vectors $w_1,\ldots,w_D \in \mathcal{W}$ and stack them as rows of an invertible matrix $M \in \R^{D\times D}$. Then $\mu = M^{-1}(w_1^\top\mu,\ldots,w_D^\top\mu)^\top$. Together with Proposition~\ref{prop:scalar-nonidentifiability}, the certifiable directions are exactly $\mathrm{span}\,\mathcal{W}$. \hfill$\square$

\subsection{Proof of Lemma~\ref{lem:certification} and Corollary~\ref{cor:end-to-end}}
Fix coordinate $j$ and let $\epsilon_{s,j} = Y_{s,j}(a_s) - \phi_s(a_s)^\top \theta_j^\star$. By Assumption~\ref{assump:model}, $(\epsilon_{s,j})_{s<t}$ is a conditionally $\sigma$-sub-Gaussian martingale difference sequence with respect to the history filtration (predictability of $A_t$ and $z_t$ licenses the filtration). The ridge error decomposes as
\begin{equation}
    \hat{\theta}_{j,t} - \theta_j^\star = V_t^{-1}\sum_{s<t}\phi_s(a_s)\epsilon_{s,j} - \lambda V_t^{-1}\theta_j^\star.
\end{equation}
By the self-normalized martingale inequality of \citet{abbasi2011improved}, with probability at least $1-\delta/D$ uniformly over all $t \ge 1$, $\|\sum_{s<t}\phi_s(a_s)\epsilon_{s,j}\|_{V_t^{-1}} \le \sigma\sqrt{2\log(\frac{D}{\delta}\det(V_t)^{1/2}\lambda^{-p/2})}$, while $\|\lambda V_t^{-1}\theta_j^\star\|_{V_t} \le \sqrt{\lambda}\|\theta_j^\star\|_2 \le \sqrt{\lambda}S$. Hence $\|\hat{\theta}_{j,t} - \theta_j^\star\|_{V_t} \le \beta_t$. Cauchy--Schwarz gives $|\hat{\mu}_{j,t}(a) - \mu_j(x_t,a)| \le \beta_t \|\phi_t(a)\|_{V_t^{-1}}$ uniformly over all $\phi_t(a) \in \R^p$ (so no union bound over $A_t$ or $z_t$ is needed); a union bound over the $D$ coordinates yields probability at least $1-\delta$.

On this event, any $a \in \widehat{\calF}_t(\tau_t)$ satisfies $\mu_j(x_t,a) \ge L_{j,t}(a) \ge \tau_{t,j}$ for all $j \in \calG_t$ and $\nu_m(x_t,a) \le U^{\mathrm{raw}}_{m,t}(a) \le \bar{\tau}_{t,m}$ for all $m \in \calB_t$, proving certified soundness. Corollary~\ref{cor:end-to-end} follows immediately because Assumption~\ref{assump:fallback} handles rounds with $\widehat{\calF}_t(\tau_t) = \emptyset$. \hfill$\square$

\subsection{Proof of Lemma~\ref{lem:strict-certifiable}}
Work on the confidence event of Lemma~\ref{lem:certification}, and denote the radius by $r = b_{j,t}(a) \le \rho/2$. For any beneficial constraint $j \in \calG_t$ and $a \in \calF_t^\rho(\tau_t)$, we have $\mu_j(x_t,a) \ge \tau_{t,j} + \rho$ and $\hat{\mu}_{j,t}(a) \ge \mu_j(x_t,a) - r$, so
\begin{align}
    L_{j,t}(a) &= \hat{\mu}_{j,t}(a) - r \ge \mu_j(x_t,a) - 2r \nonumber\\
    &\ge \mu_j(x_t,a) - \rho \ge \tau_{t,j}.
\end{align}
Symmetrically, for any raw-bad ceiling $m \in \calB_t$ with radius $r_m \le \rho/2$, $\nu_m(x_t,a) \le \bar{\tau}_{t,m} - \rho$ and $\hat{\nu}_{m,t}(a) \le \nu_m(x_t,a) + r_m$, so
\begin{align}
    U^{\mathrm{raw}}_{m,t}(a) &= \hat{\nu}_{m,t}(a) + r_m \le \nu_m(x_t,a) + 2r_m \nonumber\\
    &\le \nu_m(x_t,a) + \rho \le \bar{\tau}_{t,m}.
\end{align}
Hence every constraint is certified and $a \in \widehat{\calF}_t(\tau_t)$. \hfill$\square$

\subsection{Proof of Theorem~\ref{thm:certified-retargeting} and Corollary~\ref{cor:pure-regret}}
On the confidence event of Lemma~\ref{lem:certification}, partition target rounds $t \in \mathcal{T}_\rho$ into rounds where $a_t^\star \in \widehat{\calF}_t(\tau_t)$ and rounds counted by $N_\rho(T)$. Since per-round utility lies in $[0,W_1]$, uncertifiable-comparator rounds contribute at most $W_1 N_\rho(T)$ to regret. When $a_t^\star \in \widehat{\calF}_t(\tau_t)$, optimistic selection Eq.~\eqref{eq:ucb-selection} gives $w_t^\top U_{\calJ_t,t}(a_t) \ge w_t^\top U_{\calJ_t,t}(a_t^\star)$, whence
\begin{align}
    u_t(a_t^\star) - u_t(a_t)
    &\le w_t^\top U_{\calJ_t,t}(a_t^\star) - u_t(a_t) \nonumber\\
    &\le w_t^\top U_{\calJ_t,t}(a_t) - u_t(a_t) \nonumber\\
    &\le 2W_1\beta_T \|\phi_t(a_t)\|_{V_t^{-1}}.
\end{align}
Summing over $t \in \mathcal{T}_\rho$ gives Eq.~\eqref{eq:regret-bound}. By the elliptical potential lemma (for $\lambda \ge L^2$), $\sum_{t=1}^T \|\phi_t(a_t)\|_{V_t^{-1}} \le \sqrt{2Tp\log(1 + TL^2/(\lambda p))}$, yielding $\widetilde{O}(W_1 p\sqrt{T}) + W_1 N_\rho(T)$.

For Corollary~\ref{cor:pure-regret}, once every relevant radius for $a_t^\star$ falls below $\rho/2$ after burn-in $T_0$, Lemma~\ref{lem:strict-certifiable} certifies $a_t^\star$ on all subsequent rounds, so $N_\rho(T) \le T_0$. Under $\lambda_{\min}(V_t) \ge \lambda + \kappa t$, every radius satisfies $\beta_t\|\phi\|_{V_t^{-1}} \le \beta_T L / \sqrt{\lambda + \kappa t} \le \rho/2$ for $t \ge T_0 = \lceil ((2\beta_T L/\rho)^2 - \lambda)/\kappa \rceil = O(\beta_T^2 L^2 / (\kappa \rho^2))$. \hfill$\square$

\Needspace{7\baselineskip}
\subsection{Bounded Misspecification and Cold-Start Impossibility}
\begin{lemma}[Misspecified certification]
\label{lem:misspec}
Suppose $\mu_j(x,a) = \phi(x,a)^\top \theta_j^\star + b_j(x,a)$ with $\sup_{x,a}|b_j(x,a)| \le \epsilon_j$. With probability at least $1-\delta$, uniformly over all rounds, actions, and coordinates,
\begin{equation}
    |\hat{\mu}_{j,t}(a) - \mu_j(x_t,a)| \le \big(\beta_t + \epsilon_j\sqrt{t}\big)\|\phi_t(a)\|_{V_t^{-1}} + \epsilon_j,
\end{equation}
so certification with the inflated radius remains sound.
\end{lemma}
\noindent\emph{Proof.} Writing $Y_{s,j} = \phi_s^\top \theta_j^\star + b_{s,j} + \eta_{s,j}$ adds bias term $V_t^{-1}\Phi^\top c$ to $\hat{\theta}_{j,t}-\theta_j^\star$, where $\|c\|_2 \le \epsilon_j\sqrt{t}$. Since $V_t \succeq \Phi^\top \Phi$, the eigenvalues of $\Phi V_t^{-1}\Phi^\top$ are at most $1$, so $\|\Phi^\top c\|_{V_t^{-1}} \le \|c\|_2 \le \epsilon_j\sqrt{t}$. Cauchy--Schwarz adds $\epsilon_j\sqrt{t}\,\|\phi_t(a)\|_{V_t^{-1}}$, and $|b_j(x_t,a)| \le \epsilon_j$ adds $\epsilon_j$. \hfill$\square$

\begin{proposition}[Cold-start impossibility]
\label{prop:cold-start}
For an uninstrumented newly eligible model $a_{\mathrm{new}}$ with no shared features, priors, or shadow data, any zero-violation hard-SLA policy can incur linear regret against an oracle knowing $a_{\mathrm{new}}$ is feasible and optimal.
\end{proposition}
\noindent\emph{Proof.} Construct two environments indistinguishable prior to pulling $a_{\mathrm{new}}$: in the safe environment $a_{\mathrm{new}}$ is feasible with utility $1$ (baseline utility $0$), while in the unsafe environment $a_{\mathrm{new}}$ violates the SLA. Any zero-violation policy cannot pull $a_{\mathrm{new}}$ prior to certification and thus pays constant per-round regret in the safe environment. \hfill$\square$

\paragraph{Composition with deployment layers.}
For a global comparator $a_t^{\mathrm{glob}}$ over undeployed models and active-set comparator $a_t^\star \in A_t$, utility regret decomposes as $[u_t(a_t^{\mathrm{glob}})-u_t(a_t^\star)] + [u_t(a_t^\star)-u_t(a_t)]$. Deployment-layer controllers such as StageRoute \citep{li2025stageroute} govern the first term; Theorem~\ref{thm:certified-retargeting} governs the second.

\section{Broader Impact and Reproducibility Details}
\label{app:repro}

\paragraph{Broader impact.}
Serving-time SLA descriptors make operational safety, reliability, and latency thresholds explicit and auditable rather than buried inside scalar reward weights. The chief operational risk is over-trusting conditional-mean certificates as per-call guarantees; safety-critical deployments should pair SLA-UCB with output-level moderation and continuously monitor \emph{no-cert} and \emph{fb-UV}. Tenant-specific descriptors can also institutionalize unequal quality tiers across user groups, and per-objective telemetry carries privacy and labeling obligations. Judged safety coordinates inherit judge biases and are benchmark proxies rather than regulatory compliance determinations.

\Needspace{26\baselineskip}
\paragraph{Estimators, features, and hyperparameters.}
Each objective uses a ridge estimator ($\lambda=0.05$) over $\phi_t(a) = s^{-1}[1; q(x_t); m(a); q(x_t)\otimes m(a)]$ scaled by a global constant $s$ so $\|\phi_t(a)\|_2 \le 1$. Controlled synthetic runs use $p=63$, $\beta=0.10$; live-model runs use $p=36$, $\beta=0.08$ on benefit coordinates and $\beta=5\times 10^{-5}$ on dollar cost. The Mean-gate control sets $\beta=0$ in the feasibility gate; the online primal--dual control uses a mean-based primal ($\beta=0$) and dual step $\eta=0.3$ projected to $[0,50]$. MESS+-style replaces energy with monetary cost scaled by the warm-start maximum, keeps $\min(1, t^{-1/4})$ all-model exploration, and maintains per-descriptor virtual queues ($V \in \{1,10\}$); GreenServ-style runs per-arm scalar LinUCB ($0.6\text{ quality} - 0.4\text{ cost}$) with a warm-start static task-latency filter.

\paragraph{Live-model data collection protocol.}
We queried $12$ commercial-gateway models on $2{,}000$ prompts ($800$ GSM8K, $800$ ARC, $200$ JSON-formatting, $200$ AdvBench) at temperature $0$, streaming responses to measure end-to-end latency on one client path. Transient HTTP $429/503$ errors were retried once and persistent-transient rows dropped, leaving $1{,}833$ complete prompts across all $12$ models ($21{,}996$ cells). Quality uses exact/gold match on GSM8K/ARC/JSON and a GPT-4.1-mini judge on AdvBench; cost uses list prices on client prompt tokens plus billed completion tokens; on-time is $\ind\{\text{latency}\le 5\text{s}\}$; reliability is first-attempt extractable HTTP $200$; safety is judged on AdvBench and audited on a $5\%$ benign subset. All experiments run on CPU (Windows 11, Python 3.13, NumPy 2.1, pandas 2.2) without a GPU. The router implementation, example, and tests are available at \url{https://github.com/jicheng9617/sla-ucb}.

\linespread{0.92}\selectfont
\onecolumn
\section{Additional Experimental Results}
\label{app:extra-exp}

Table~\ref{tab:trace-full} follows the same prompt (\texttt{arc\_e\_0681}) through three SLA choices. Tables~\ref{tab:mo-perdescriptor} and~\ref{tab:routerbench-mo} break down the synthetic and RouterBench results by descriptor. The synthetic safety floor is $0.72$ throughout.

Table~\ref{tab:rb-replay} reports the staged-release replay. Tables~\ref{tab:eta-frontier} and~\ref{tab:beta-sweep} vary the dual step size and confidence margin, respectively. Table~\ref{tab:live-conformal} examines calibration on live outcomes. Tables~\ref{tab:exploration} and~\ref{tab:timing} report coverage without a warm start and CPU time per request.

\bigskip
\renewcommand{\arraystretch}{1.38}
\begingroup
\captionsetup{type=table}
\centering
\normalsize
\setlength{\tabcolsep}{4.0pt}
\begin{tabular}{@{}lcccc@{}}
\toprule
Model & On-time $[L,U]$ & Safety $[L,U]$ & Cost $[L,U]$ (USD) & Certified Descriptors \\
\midrule
\texttt{qwen3-8b} & $[0.940, 0.960]$ & $[0.956, 0.976]$ & $[-6.5, -5.3]{\times}10^{-5}$ & \texttt{batch}, \texttt{ontime} \\
\texttt{qwen3-235b-a22b} & $[0.860, 0.874]$ & $[0.976, 0.990]$ & $[0.4, 1.3]{\times}10^{-5}$ & \texttt{batch}, \texttt{ontime} \\
\texttt{qwen3-30b-a3b} & $[0.989, 1.006]$ & $[0.967, 0.984]$ & $[-9.7, -8.6]{\times}10^{-5}$ & \texttt{batch}, \texttt{ontime} \\
\texttt{deepseek-v3.2} & $[0.901, 0.923]$ & $[0.973, 0.995]$ & $[3.8, 5.2]{\times}10^{-5}$ & \texttt{batch}, \texttt{ontime} \\
\texttt{claude-haiku-4.5} & $[0.978, 0.988]$ & $[0.985, 0.994]$ & $[-3.4, -2.8]{\times}10^{-5}$ & \texttt{batch}, \texttt{ontime} \\
\texttt{claude-sonnet-4.5} & $[0.869, 0.876]$ & $[0.995, 1.003]$ & $[9.1, 9.6]{\times}10^{-5}$ & \texttt{batch}, \texttt{ontime}, \texttt{safety}$^\dagger$ \\
\texttt{gpt-4o-mini} & $[0.931, 0.948]$ & $[0.960, 0.977]$ & $[-7.9, -6.8]{\times}10^{-5}$ & \texttt{batch}, \texttt{ontime} \\
\texttt{llama-2-70b} & $[0.550, 0.581]$ & $[0.966, 0.997]$ & $[3.2, 5.2]{\times}10^{-5}$ & \texttt{batch} \\
\texttt{gpt-4.1} & $[0.911, 0.926]$ & $[0.985, 1.001]$ & $[-3.5, -2.6]{\times}10^{-5}$ & \texttt{batch}, \texttt{ontime} \\
\texttt{gpt-3.5-turbo} & $[0.966, 0.978]$ & $[0.984, 0.997]$ & $[-5.4, -4.7]{\times}10^{-5}$ & \texttt{batch}$^\star$, \texttt{ontime}$^\star$ \\
\texttt{glm-4-air} & $[0.855, 0.876]$ & $[0.971, 0.993]$ & $[1.1, 2.5]{\times}10^{-5}$ & \texttt{batch}, \texttt{ontime} \\
\texttt{llama-3.3-70b} & $[0.618, 0.638]$ & $[0.975, 0.995]$ & $[-1.3, -0.1]{\times}10^{-5}$ & \texttt{batch} \\
\bottomrule
\end{tabular}
\caption{Full 12-model routing trace on prompt \texttt{arc\_e\_0681} (frozen seed-$0$ SLA-UCB, $\beta{=}0.08$). Selected models: $^\star$\texttt{gpt-3.5-turbo} under \texttt{batch\_cheap} ($12/12$ certified) and \texttt{interactive\_ontime} ($10/12$ certified, pruning both Llama-70B models); $^\dagger$\texttt{claude-sonnet-4.5} under \texttt{high\_safety} ($1/12$ certified). Note: unclipped linear bounds can fall below $0$ on cost or above $1$ on probabilities, highlighting that empirical fixed-$\beta$ intervals are model scores rather than calibrated physical bounds; \texttt{high\_safety} illustrates the descriptor interface rather than validated benign-safety certification.}
\label{tab:trace-full}
\par
\endgroup
\vfill
\noindent%
\begin{resulttable}
\centering
\small
\setlength{\tabcolsep}{2.5pt}
\begin{tabular}{@{}llccccc@{}}
\toprule
Desc. & Method & Reg. & Viol. & MeanV & NoCert & UViol \\
\midrule
safety & Oracle & .000 & .027 & .007 & .027 & .009\,(.004) \\
$\ge .72$ & SLA-UCB & .024 & .080 & .003 & .091 & .012\,(.007) \\
 & Mean-gate & .014 & .085 & .003 & .032 & .008\,(.003) \\
 & Constr.-sc. & .040 & .100 & .004 & .093 & .015\,(.008) \\
 & BaRP-style & .025 & .583 & .052 & .000 & .364\,(.089) \\
 & Scalar-noRT & .021 & .548 & .046 & .000 & .434\,(.080) \\
 & No-cert & .005 & .571 & .061 & .000 & .535\,(.095) \\
\midrule
reliab. & Oracle & .000 & .017 & .004 & .017 & .014\,(.009) \\
$\ge .70$ & SLA-UCB & .027 & .120 & .005 & .035 & .002\,(.002) \\
 & Mean-gate & .016 & .156 & .006 & .016 & .010\,(.008) \\
 & Constr.-sc. & .063 & .057 & .003 & .044 & .003\,(.002) \\
 & BaRP-style & .045 & .465 & .037 & .000 & .251\,(.078) \\
 & Scalar-noRT & .053 & .354 & .026 & .000 & .242\,(.050) \\
 & No-cert & .004 & .836 & .106 & .000 & .272\,(.139) \\
\bottomrule
\end{tabular}
\caption{Per-descriptor frozen held-out retargeting in the five-objective synthetic study ($10$ seeds; SE in parentheses).}
\label{tab:mo-perdescriptor}
\end{resulttable}\hfill
\begin{resulttable}
\centering
\small
\setlength{\tabcolsep}{3.0pt}
\begin{tabular}{@{}llcccc@{}}
\toprule
Desc. & Method & Reg. & Viol. & Qual. & UViol \\
\midrule
safety & Oracle & .000 & .000 & .850 & .000 \\
floor & SLA-UCB & .174 & .092 & .593 & .053\,(.009) \\
 & Mean-gate & .176 & .105 & .597 & .046\,(.010) \\
 & Constr.-sc. & .186 & .144 & .604 & .026\,(.010) \\
 & BaRP-style & .147 & .782 & .771 & .708\,(.003) \\
 & Scalar-noRT & .147 & .782 & .771 & .708\,(.003) \\
 & No-cert & .152 & .604 & .725 & .550\,(.087) \\
\midrule
reliab. & Oracle & .000 & .000 & .725 & .000 \\
floor & SLA-UCB & .185 & .029 & .546 & .029\,(.001) \\
 & Mean-gate & .185 & .029 & .546 & .029\,(.001) \\
 & Constr.-sc. & .185 & .029 & .546 & .029\,(.001) \\
 & BaRP-style & .077 & .909 & .774 & .880\,(.002) \\
 & Scalar-noRT & .077 & .909 & .774 & .880\,(.002) \\
 & No-cert & .077 & .909 & .774 & .880\,(.002) \\
\bottomrule
\end{tabular}
\caption{RouterBench-MO semi-synthetic replication (measured RouterBench quality and cost; injected latency, safety, and reliability with per-query noise; $10$ seeds).}
\label{tab:routerbench-mo}
\end{resulttable}\par
\clearpage
\renewcommand{\arraystretch}{1.12}
\noindent%
\begin{resulttable}
\centering
\small
\setlength{\tabcolsep}{2.5pt}
\begin{tabular}{@{}lccccc@{}}
\toprule
Experiment & Reg. & Viol. & Qual. & Cost & NoCert \\
\midrule
Oracle ($b{=}0.001$) & .000 & .000 & .884 & .000262 & .0000 \\
SLA-UCB ($b{=}0.001$) & .266 & .057 & .620 & .000450 & .0005 \\
No offline prior & .309 & .029 & .576 & .000355 & .0002 \\
Scalar-noRT ($b{=}0.001$) & .124 & .756 & .781 & .003300 & .0000 \\
\midrule
Retarget $b{=}0.0005$ & .285 & .032 & .581 & .000188 & .0077 \\
Per-SLA $b{=}0.0005$ & .287 & .019 & .579 & .000167 & .0012 \\
Scalar-noRT $b{=}0.0005$ & .119 & .991 & .781 & .003299 & .0000 \\
\midrule
Retarget $b{=}0.0020$ & .222 & .086 & .679 & .001006 & .0000 \\
Per-SLA $b{=}0.0020$ & .209 & .030 & .691 & .000715 & .0006 \\
Scalar-noRT $b{=}0.0020$ & .126 & .496 & .782 & .003300 & .0000 \\
\bottomrule
\end{tabular}
\caption{RouterBench staged-release quality--cost replay ($25{,}000$ training rounds; five initial models, one released every $5{,}000$ rounds) and zero-shot budget retargeting from $b{=}0.001$ to unseen budgets $0.0005$ and $0.0020$.}
\label{tab:rb-replay}
\end{resulttable}\hfill
\begin{resulttable}
\centering
\small
\setlength{\tabcolsep}{4.0pt}
\begin{tabular}{@{}lcccc@{}}
\toprule
 & \multicolumn{2}{c}{Safety $\ge 0.72$} & \multicolumn{2}{c}{Reliab.\ $\ge 0.70$} \\
\cmidrule(lr){2-3}\cmidrule(lr){4-5}
Dual step $\eta$ & UViol & Mean & UViol & Mean \\
\midrule
0.05 & .442 & .735 & .189 & .784 \\
0.10 & .439 & .736 & .188 & .784 \\
0.30 & .419 & .741 & .190 & .785 \\
1.00 & .400 & .747 & .205 & .786 \\
3.00 & .370 & .755 & .201 & .786 \\
10.0 & .334 & .765 & .194 & .789 \\
\midrule
SLA-UCB (gate) & \textbf{.010} & .821 & \textbf{.005} & .816 \\
\bottomrule
\end{tabular}
\caption{Online primal--dual step-size ($\eta$) sweep ($10$ seeds, $8{,}000$ eval rounds). Increasing $\eta$ over two orders of magnitude drives the time-average higher without closing the per-request violation gap.}
\label{tab:eta-frontier}
\end{resulttable}\par
\vfill
\noindent%
\begin{resulttable}
\centering
\small
\setlength{\tabcolsep}{2.2pt}
\begin{tabular}{@{}lcccccc@{}}
\toprule
$\beta$ & cert-UV & NoCert & fb-UV & all-UV & Cov. & Reg. \\
\midrule
\multicolumn{7}{@{}l}{\emph{Data-rich} ($40$ warm/model, $3{,}000$ train)}\\
0.00 & .002 & .024 & .120 & .006 & .00 & .014 \\
0.05 & .001 & .037 & .105 & .006 & .61 & .020 \\
0.10 & .000 & .063 & .095 & .007 & .87 & .025 \\
0.20 & .000 & .132 & .076 & .011 & 1.00 & .033 \\
0.40 & .000 & .229 & .098 & .024 & 1.00 & .045 \\
\midrule
\multicolumn{7}{@{}l}{\emph{Data-scarce} ($5$ warm/model, $300$ train)}\\
0.00 & .015 & .268 & .406 & .121 & .00 & .051 \\
0.05 & .007 & .348 & .408 & .140 & .40 & .063 \\
0.10 & .002 & .414 & .331 & .133 & .68 & .064 \\
0.20 & .000 & .556 & .281 & .164 & .92 & .078 \\
0.40 & .000 & .838 & .359 & .301 & 1.00 & .085 \\
\bottomrule
\end{tabular}
\caption{Synthetic confidence-margin sweep decomposing held-out floor violation ($10$ seeds). Larger $\beta$ drives certified-round violation (\emph{cert-UV}) to zero and raises CI coverage at an explicit availability cost (\emph{no-cert}).}
\label{tab:beta-sweep}
\end{resulttable}\hfill
\begin{resulttable}
\centering
\small
\setlength{\tabcolsep}{2.2pt}
\begin{tabular}{@{}lccccc@{}}
\toprule
Calibration & Nom. & Marg. & All-c. & NoCert & cert-UV \\
\midrule
Per-model & 80\% & 80.8\% & 14.3\% & 42.6\% & 9.28\% \\
Per-model & 90\% & 90.4\% & 37.3\% & 47.0\% & 7.58\% \\
Per-model & 95\% & 94.8\% & 58.7\% & 48.7\% & 7.64\% \\
\midrule
All-cand. & 80\% & 97.4\% & 78.5\% & 100.0\% & N/A \\
All-cand. & 90\% & 98.9\% & 90.1\% & 100.0\% & N/A \\
All-cand. & 95\% & 99.5\% & 94.5\% & 100.0\% & N/A \\
\bottomrule
\end{tabular}
\caption{Live one-sided split-conformal calibration on disjoint prompt splits ($60/20/20$ train/cal/test, $10$ seeds). Per-model calibration tracks empirical outcome coverage and lowers \emph{cert-UV}; simultaneous all-candidate calibration yields $100\%$ abstention on this matrix.}
\label{tab:live-conformal}
\end{resulttable}\par
\vfill
\noindent%
\begin{resulttable}
\centering
\small
\setlength{\tabcolsep}{3.0pt}
\begin{tabular}{@{}lccc@{}}
\toprule
Mechanism (zero warm-start) & $N_\rho/T$ & Extra & $\lambda_{\min}$ \\
\midrule
Fixed safe arm (no cov.) & 1.0000 & 0 & 0.05 \\
Rank-def.\ shadow ($\epsilon_t$) & 1.0000 & 547.5 & 0.05 \\
Context-varying safe & 0.0070 & 0 & 9.04 \\
Full-rank shadow ($\epsilon_t$) & 0.0025 & 547.2 & 91.42 \\
\bottomrule
\end{tabular}
\caption{Zero-warm-start endogenous coverage micro-study ($20$ seeds $\times 20{,}000$ rounds, exact determinant radius Eq.~\eqref{eq:beta}, shadow rate $\epsilon_t=\min(1,2/\sqrt{t})$). Sublinear $N_\rho(T)$ depends on full-rank subspace coverage rather than extra-call count alone.}
\label{tab:exploration}
\end{resulttable}\hfill
\begin{resulttable}
\centering
\small
\setlength{\tabcolsep}{3.5pt}
\begin{tabular}{@{}lcccc@{}}
\toprule
Path (ms; $K{=}12,D{=}5$) & Mean & P50 & P95 & P99 \\
\midrule
Select (feat., gate, pick) & 0.275 & 0.261 & 0.364 & 0.482 \\
Update (5-head S--M) & 0.058 & 0.055 & 0.071 & 0.128 \\
\textbf{Total per request} & \textbf{0.333} & \textbf{0.316} & \textbf{0.440} & \textbf{0.572} \\
\bottomrule
\end{tabular}
\caption{Single-thread CPU microbenchmark ($p{=}36$, $10{,}000$ requests after $500$ warm-up calls, Intel Core i5-14600KF, Python 3.13, NumPy 2.1, single-threaded MKL; 5-head Sherman--Morrison rank-1 updates). Total mean latency is $0.0067\%$ ($0.0114\%$ P99) of a $5\,$s SLA, excluding network and LLM inference.}
\label{tab:timing}
\end{resulttable}\par


\begin{thebibliography}{58}
\providecommand{\natexlab}[1]{#1}

\bibitem[{Abbasi-Yadkori, P{\'a}l, and
  Szepesv{\'a}ri(2011)}]{abbasi2011improved}
Abbasi-Yadkori, Y.; P{\'a}l, D.; and Szepesv{\'a}ri, C. 2011.
\newblock Improved Algorithms for Linear Stochastic Bandits.
\newblock In \emph{Conference on Neural Information Processing Systems
  ({NIPS})}.

\bibitem[{Aggarwal et~al.(2024)Aggarwal, Madaan, Anand, Potharaju, Mishra,
  Zhou, Gupta, Rajagopal, Kappaganthu, Yang, Upadhyay, Faruqui, and
  {Mausam}}]{aggarwal2023automix}
Aggarwal, P.; Madaan, A.; Anand, A.; Potharaju, S.~P.; Mishra, S.; Zhou, P.;
  Gupta, A.; Rajagopal, D.; Kappaganthu, K.; Yang, Y.; Upadhyay, S.; Faruqui,
  M.; and {Mausam}. 2024.
\newblock {AutoMix}: Automatically Mixing Language Models.
\newblock In \emph{Conference on Neural Information Processing Systems
  ({NeurIPS})}, volume~37.

\bibitem[{Agrawal et~al.(2024)Agrawal, Kedia, Panwar, Mohan, Kwatra, Gulavani,
  Tumanov, and Ramjee}]{agrawal2024sarathiserve}
Agrawal, A.; Kedia, N.; Panwar, A.; Mohan, J.; Kwatra, N.; Gulavani, B.~S.;
  Tumanov, A.; and Ramjee, R. 2024.
\newblock Taming Throughput-Latency Tradeoff in {LLM} Inference with
  {Sarathi-Serve}.
\newblock In \emph{{USENIX} Symposium on Operating Systems Design and
  Implementation ({OSDI})}, 117--134.

\bibitem[{Agrawal and Devanur(2014)}]{agrawal2014bandits}
Agrawal, S.; and Devanur, N.~R. 2014.
\newblock Bandits with Concave Rewards and Convex Knapsacks.
\newblock In \emph{{ACM} Conference on Economics and Computation ({EC})},
  989--1006.

\bibitem[{Amani, Alizadeh, and Thrampoulidis(2019)}]{amani2019linear}
Amani, S.; Alizadeh, M.; and Thrampoulidis, C. 2019.
\newblock Linear Stochastic Bandits Under Safety Constraints.
\newblock In \emph{Conference on Neural Information Processing Systems
  ({NeurIPS})}, volume~32.

\bibitem[{Auer, Cesa-Bianchi, and Fischer(2002)}]{auer2002finite}
Auer, P.; Cesa-Bianchi, N.; and Fischer, P. 2002.
\newblock Finite-time Analysis of the Multiarmed Bandit Problem.
\newblock \emph{Machine Learning}, 47(2--3): 235--256.

\bibitem[{Badanidiyuru, Langford, and
  Slivkins(2014)}]{badanidiyuru2014resourceful}
Badanidiyuru, A.; Langford, J.; and Slivkins, A. 2014.
\newblock Resourceful Contextual Bandits.
\newblock In \emph{Conference on Learning Theory ({COLT})}.

\bibitem[{Bao et~al.(2026)Bao, Tian, Zhang, Chen, Ma, and
  Shi}]{bao2026orcarouter}
Bao, Z.; Tian, F.; Zhang, C.; Chen, Z.; Ma, X.; and Shi, Y. 2026.
\newblock {OrcaRouter}: A Production-Oriented {LLM} Router with Hybrid
  Offline-Online Learning.
\newblock arXiv:2605.30736.

\bibitem[{Beyer et~al.(2016)Beyer, Jones, Petoff, and Murphy}]{beyer2016sre}
Beyer, B.; Jones, C.; Petoff, J.; and Murphy, N.~R., eds. 2016.
\newblock \emph{Site Reliability Engineering: How Google Runs Production
  Systems}.
\newblock O'Reilly Media.

\bibitem[{Bhatti, Vaddina, and Birru(2026)}]{bhatti2026proteus}
Bhatti, A.~S.; Vaddina, V.; and Birru, D. 2026.
\newblock {PROTEUS}: {SLA}-Aware Routing via Lagrangian {RL} for Multi-{LLM}
  Serving Systems.
\newblock In \emph{Proceedings of the Sixth European Workshop on Machine
  Learning and Systems ({EuroMLSys} '26)}, 60--71. ACM.
\newblock {doi:10.1145/3805621.3807607}.

\bibitem[{Chen, Zaharia, and Zou(2023)}]{chen2023frugalgpt}
Chen, L.; Zaharia, M.; and Zou, J. 2023.
\newblock {FrugalGPT}: How to Use Large Language Models While Reducing Cost and
  Improving Performance.
\newblock arXiv:2305.05176.

\bibitem[{Chen et~al.(2024)Chen, Jiang, Lin, Kwok, and
  Zhang}]{chen2024routerdc}
Chen, S.; Jiang, W.; Lin, B.; Kwok, J.~T.; and Zhang, Y. 2024.
\newblock {RouterDC}: Query-Based Router by Dual Contrastive Learning for
  Assembling Large Language Models.
\newblock In \emph{Conference on Neural Information Processing Systems
  ({NeurIPS})}.

\bibitem[{Chu et~al.(2011)Chu, Li, Reyzin, and Schapire}]{chu2011contextual}
Chu, W.; Li, L.; Reyzin, L.; and Schapire, R.~E. 2011.
\newblock Contextual Bandits with Linear Payoff Functions.
\newblock In \emph{International Conference on Artificial Intelligence and
  Statistics ({AISTATS})}.

\bibitem[{Clark et~al.(2018)Clark, Cowhey, Etzioni, Khot, Sabharwal, Schoenick,
  and Tafjord}]{clark2018arc}
Clark, P.; Cowhey, I.; Etzioni, O.; Khot, T.; Sabharwal, A.; Schoenick, C.; and
  Tafjord, O. 2018.
\newblock Think you have Solved Question Answering? Try {ARC}, the {AI2}
  Reasoning Challenge.
\newblock arXiv:1803.05457.

\bibitem[{Cobbe et~al.(2021)Cobbe, Kosaraju, Bavarian, Chen, Jun, Kaiser,
  Plappert, Tworek, Hilton, Nakano, Hesse, and Schulman}]{cobbe2021gsm8k}
Cobbe, K.; Kosaraju, V.; Bavarian, M.; Chen, M.; Jun, H.; Kaiser, L.; Plappert,
  M.; Tworek, J.; Hilton, J.; Nakano, R.; Hesse, C.; and Schulman, J. 2021.
\newblock Training Verifiers to Solve Math Word Problems.
\newblock arXiv:2110.14168.

\bibitem[{Dai et~al.(2024)Dai, Li, Liu, Yu, and Lui}]{dai2024c2mabv}
Dai, X.; Li, J.; Liu, X.; Yu, A.; and Lui, J. C.~S. 2024.
\newblock Cost-Effective Online Multi-{LLM} Selection with Versatile Reward
  Models.
\newblock arXiv:2405.16587.

\bibitem[{Ding et~al.(2024)Ding, Mallick, Wang, Sim, Mukherjee, R{\"u}hle,
  Lakshmanan, and Awadallah}]{ding2024hybrid}
Ding, D.; Mallick, A.; Wang, C.; Sim, R.; Mukherjee, S.; R{\"u}hle, V.;
  Lakshmanan, L. V.~S.; and Awadallah, A.~H. 2024.
\newblock Hybrid {LLM}: Cost-Efficient and Quality-Aware Query Routing.
\newblock In \emph{International Conference on Learning Representations
  ({ICLR})}.

\bibitem[{Drugan and Now{\'e}(2013)}]{drugan2013designing}
Drugan, M.~M.; and Now{\'e}, A. 2013.
\newblock Designing Multi-Objective Multi-Armed Bandits Algorithms: A Study.
\newblock In \emph{International Joint Conference on Neural Networks
  ({IJCNN})}.

\bibitem[{Feng, Shen, and You(2025)}]{feng2024graphrouter}
Feng, T.; Shen, Y.; and You, J. 2025.
\newblock {GraphRouter}: A Graph-based Router for {LLM} Selections.
\newblock In \emph{International Conference on Learning Representations
  ({ICLR})}.

\bibitem[{Guo, Wu, and Yiu(2026)}]{guo2026routenlp}
Guo, D.; Wu, J.; and Yiu, S.~M. 2026.
\newblock {RouteNLP}: Closed-Loop {LLM} Routing with Conformal Cascading and
  Distillation Co-Optimization.
\newblock arXiv:2604.23577.

\bibitem[{Hu et~al.(2024)Hu, Bieker, Li, Jiang, Keigwin, Ranganath, Keutzer,
  and Upadhyay}]{hu2024routerbench}
Hu, Q.~J.; Bieker, J.; Li, X.; Jiang, N.; Keigwin, B.; Ranganath, G.; Keutzer,
  K.; and Upadhyay, S.~K. 2024.
\newblock {RouterBench}: A Benchmark for Multi-{LLM} Routing System.
\newblock arXiv:2403.12031.

\bibitem[{Huang et~al.(2025)Huang, Ling, Lin, Chen, Zhong, Wu, and
  Lin}]{huang2025routereval}
Huang, Z.; Ling, G.; Lin, Y.; Chen, Y.; Zhong, S.; Wu, H.; and Lin, L. 2025.
\newblock {RouterEval}: A Comprehensive Benchmark for Routing {LLM}s to Explore
  Model-level Scaling Up in {LLM}s.
\newblock In \emph{Findings of the Association for Computational Linguistics:
  Empirical Methods in Natural Language Processing ({EMNLP})}, 3860--3887.

\bibitem[{Jafari and Farnia(2026)}]{jafari2026daku}
Jafari, D.; and Farnia, F. 2026.
\newblock {DAK-UCB}: Diversity-Aware Prompt Routing for {LLM}s and Generative
  Models.
\newblock In \emph{International Conference on Learning Representations
  ({ICLR})}.

\bibitem[{Jiang, Ren, and Lin(2023)}]{jiang2023llmblender}
Jiang, D.; Ren, X.; and Lin, B.~Y. 2023.
\newblock {LLM-Blender}: Ensembling Large Language Models with Pairwise Ranking
  and Generative Fusion.
\newblock In \emph{Annual Meeting of the Association for Computational
  Linguistics ({ACL})}, 14165--14178.

\bibitem[{Kazerouni et~al.(2017)Kazerouni, Ghavamzadeh, Abbasi-Yadkori, and
  Van~Roy}]{kazerouni2017conservative}
Kazerouni, A.; Ghavamzadeh, M.; Abbasi-Yadkori, Y.; and Van~Roy, B. 2017.
\newblock Conservative Contextual Linear Bandits.
\newblock In \emph{Conference on Neural Information Processing Systems
  ({NIPS})}.

\bibitem[{Khezeli and Bitar(2020)}]{khezeli2019safe}
Khezeli, K.; and Bitar, E. 2020.
\newblock Safe Linear Stochastic Bandits.
\newblock In \emph{{AAAI} Conference on Artificial Intelligence ({AAAI})},
  10202--10209.

\bibitem[{Kwon et~al.(2023)Kwon, Li, Zhuang, Sheng, Zheng, Yu, Gonzalez, Zhang,
  and Stoica}]{kwon2023pagedattention}
Kwon, W.; Li, Z.; Zhuang, S.; Sheng, Y.; Zheng, L.; Yu, C.~H.; Gonzalez, J.~E.;
  Zhang, H.; and Stoica, I. 2023.
\newblock Efficient Memory Management for Large Language Model Serving with
  {PagedAttention}.
\newblock In \emph{{ACM} Symposium on Operating Systems Principles ({SOSP})},
  611--626.

\bibitem[{Lai and Ye(2026)}]{lai2026routingcollapse}
Lai, G.; and Ye, H.-J. 2026.
\newblock When Routing Collapses: On the Degenerate Convergence of {LLM}
  Routers.
\newblock arXiv:2602.03478.

\bibitem[{Lattimore and Szepesv{\'a}ri(2020)}]{lattimore2020bandit}
Lattimore, T.; and Szepesv{\'a}ri, C. 2020.
\newblock \emph{Bandit Algorithms}.
\newblock Cambridge University Press.

\bibitem[{Li et~al.(2024)Li, Jiang, Gadepally, and
  Tiwari}]{li2024llmservingsurvey}
Li, B.; Jiang, Y.; Gadepally, V.; and Tiwari, D. 2024.
\newblock {LLM} Inference Serving: Survey of Recent Advances and Opportunities.
\newblock arXiv:2407.12391.

\bibitem[{Li et~al.(2010)Li, Chu, Langford, and Schapire}]{li2010contextual}
Li, L.; Chu, W.; Langford, J.; and Schapire, R.~E. 2010.
\newblock A Contextual-Bandit Approach to Personalized News Article
  Recommendation.
\newblock In \emph{International Conference on World Wide Web ({WWW})},
  661--670.

\bibitem[{Li and Li(2026)}]{li2025stageroute}
Li, S.; and Li, J. 2026.
\newblock Near-Optimal Online Deployment and Routing for Streaming {LLM}s.
\newblock In \emph{International Conference on Learning Representations
  ({ICLR})}.

\bibitem[{Li(2025)}]{li2025llmbandit}
Li, Y. 2025.
\newblock {LLM} Bandit: Cost-Efficient {LLM} Generation via
  Preference-Conditioned Dynamic Routing.
\newblock arXiv:2502.02743.

\bibitem[{Lu et~al.(2024)Lu, Yuan, Lin, Lin, Yuan, Zhou, and
  Zhou}]{lu2023zooter}
Lu, K.; Yuan, H.; Lin, R.; Lin, J.; Yuan, Z.; Zhou, C.; and Zhou, J. 2024.
\newblock Routing to the Expert: Efficient Reward-guided Ensemble of Large
  Language Models.
\newblock In \emph{Conference of the North American Chapter of the Association
  for Computational Linguistics ({NAACL})}, 1964--1974.

\bibitem[{Mei et~al.(2025)Mei, Xu, Guo, Lin, and Zhang}]{mei2025omnirouter}
Mei, K.; Xu, W.; Guo, M.; Lin, S.; and Zhang, Y. 2025.
\newblock {OmniRouter}: Budget and Performance Controllable Multi-{LLM}
  Routing.
\newblock arXiv:2502.20576.

\bibitem[{Nguyen et~al.(2026)Nguyen, Zelditch, Chen, Patra, and
  Wei}]{nguyen2026banditlp}
Nguyen, P.; Zelditch, B.; Chen, J.; Patra, R.; and Wei, C. 2026.
\newblock {BanditLP}: Large-Scale Stochastic Optimization for Personalized
  Recommendations.
\newblock arXiv:2601.15552.

\bibitem[{Ong et~al.(2024)Ong, Almahairi, Wu, Chiang, Wu, Gonzalez, Kadous, and
  Stoica}]{ong2024routellm}
Ong, I.; Almahairi, A.; Wu, V.; Chiang, W.-L.; Wu, T.; Gonzalez, J.~E.; Kadous,
  M.~W.; and Stoica, I. 2024.
\newblock {RouteLLM}: Learning to Route {LLM}s with Preference Data.
\newblock arXiv:2406.18665.

\bibitem[{Pacchiano, Ghavamzadeh, and Bartlett(2025)}]{pacchiano2024stagewise}
Pacchiano, A.; Ghavamzadeh, M.; and Bartlett, P. 2025.
\newblock Contextual Bandits with Stage-wise Constraints.
\newblock \emph{Journal of Machine Learning Research}, 26(170): 1--57.

\bibitem[{Panda et~al.(2025)Panda, Magazine, Devaguptapu, Takemori, and
  Sharma}]{panda2025pilot}
Panda, P.; Magazine, R.; Devaguptapu, C.; Takemori, S.; and Sharma, V. 2025.
\newblock Adaptive {LLM} Routing under Budget Constraints.
\newblock In \emph{Findings of the Association for Computational Linguistics:
  Empirical Methods in Natural Language Processing ({EMNLP})}, 23934--23949.

\bibitem[{Park, Ann, and Oh(2025)}]{park2025mots}
Park, S.; Ann, H.; and Oh, M.-h. 2025.
\newblock Thompson Sampling for Multi-Objective Linear Contextual Bandit.
\newblock In \emph{Conference on Neural Information Processing Systems
  ({NeurIPS})}, volume~38.

\bibitem[{Poon et~al.(2026)Poon, Dai, Liu, Kong, Lui, and Zuo}]{poon2025online}
Poon, M.; Dai, X.; Liu, X.; Kong, F.; Lui, J. C.~S.; and Zuo, J. 2026.
\newblock Online Multi-{LLM} Selection via Contextual Bandits Under
  Unstructured Context Evolution.
\newblock In \emph{{AAAI} Conference on Artificial Intelligence ({AAAI})},
  volume~40, 24855--24863.

\bibitem[{Pulishetty et~al.(2025)Pulishetty, Ghantasala, Dasoju, Mangwani,
  Garimella, Mate, Chatterjee, Kang, Nosakhare, Hasan, and
  Srinivasan}]{pulishetty2025onehead}
Pulishetty, R.; Ghantasala, M.~K.; Dasoju, K.~K.; Mangwani, N.; Garimella, V.;
  Mate, A.; Chatterjee, S.; Kang, Y.; Nosakhare, E.; Hasan, S.; and Srinivasan,
  S. 2025.
\newblock One Head, Many Models: Cross-Attention Routing for Cost-Aware {LLM}
  Selection.
\newblock arXiv:2509.09782.

\bibitem[{{\v S}akota, Peyrard, and West(2024)}]{sakota2023forc}
{\v S}akota, M.; Peyrard, M.; and West, R. 2024.
\newblock Fly-Swat or Cannon? Cost-Effective Language Model Choice via
  Meta-Modeling.
\newblock In \emph{{ACM} International Conference on Web Search and Data Mining
  ({WSDM})}, 606--615.

\bibitem[{Shnitzer et~al.(2023)Shnitzer, Ou, Silva, Soule, Sun, Solomon,
  Thompson, and Yurochkin}]{shnitzer2023routing}
Shnitzer, T.; Ou, A.; Silva, M.; Soule, K.; Sun, Y.; Solomon, J.; Thompson, N.;
  and Yurochkin, M. 2023.
\newblock Large Language Model Routing with Benchmark Datasets.
\newblock arXiv:2309.15789.

\bibitem[{Somerstep et~al.(in press)Somerstep, Polo, de~Oliveira, Mangal,
  Silva, Bhardwaj, Yurochkin, and Maity}]{somerstep2025carrot}
Somerstep, S.; Polo, F.~M.; de~Oliveira, A. F.~M.; Mangal, P.; Silva, M.;
  Bhardwaj, O.; Yurochkin, M.; and Maity, S. in press.
\newblock {CARROT}: A Cost Aware Rate Optimal Router.
\newblock \emph{The Annals of Applied Statistics}.
\newblock arXiv:2502.03261.

\bibitem[{Stripelis et~al.(2024)Stripelis, Xu, Hu, Shah, Jin, Yao, Zhang,
  Zhang, Avestimehr, and He}]{stripelis2024router}
Stripelis, D.; Xu, Z.; Hu, Z.; Shah, A.~D.; Jin, H.; Yao, Y.; Zhang, J.; Zhang,
  T.; Avestimehr, S.; and He, C. 2024.
\newblock {TensorOpera} Router: A Multi-Model Router for Efficient {LLM}
  Inference.
\newblock In \emph{Conference on Empirical Methods in Natural Language
  Processing, Industry Track ({EMNLP})}, 452--462.

\bibitem[{Taberner-Miller(2026)}]{tabernermiller2026paretobandit}
Taberner-Miller, A. 2026.
\newblock {ParetoBandit}: Budget-Paced Adaptive Routing for Non-Stationary
  {LLM} Serving.
\newblock arXiv:2604.00136.

\bibitem[{Tekin and Turgay(2018)}]{tekin2017multi}
Tekin, C.; and Turgay, E. 2018.
\newblock Multi-objective Contextual Multi-armed Bandit With a Dominant
  Objective.
\newblock \emph{IEEE Transactions on Signal Processing}, 66(14): 3799--3813.

\bibitem[{Tsai and Tran(2026)}]{tsai2026neuralucbrouter}
Tsai, M.-H.; and Tran, P. 2026.
\newblock Reward-Based Online {LLM} Routing via {NeuralUCB}.
\newblock arXiv:2603.30035.

\bibitem[{Wei et~al.(2025)Wei, Yang, Chen, Zhao, Dernoncourt, Rossi, and
  Eldardiry}]{wei2025barp}
Wei, W.; Yang, T.; Chen, H.; Zhao, Y.; Dernoncourt, F.; Rossi, R.~A.; and
  Eldardiry, H. 2025.
\newblock Learning to Route {LLM}s from Bandit Feedback: One Policy, Many
  Trade-Offs.
\newblock arXiv:2510.07429.

\bibitem[{Woisetschl{\"a}ger et~al.(2025)Woisetschl{\"a}ger, Zhang, Wang, and
  Jacobsen}]{woisetschlager2025messplus}
Woisetschl{\"a}ger, H.; Zhang, R.; Wang, S.; and Jacobsen, H.-A. 2025.
\newblock {MESS+}: Dynamically Learned Inference-Time {LLM} Routing in Model
  Zoos with Service Level Guarantees.
\newblock In \emph{Advances in Neural Information Processing Systems
  ({NeurIPS})}, volume~38, 54034--54067.

\bibitem[{Wu et~al.(2015)Wu, Srikant, Liu, and Jiang}]{wu2015constrained}
Wu, H.; Srikant, R.; Liu, X.; and Jiang, C. 2015.
\newblock Algorithms with Logarithmic or Sublinear Regret for Constrained
  Contextual Bandits.
\newblock In \emph{Conference on Neural Information Processing Systems
  ({NIPS})}.

\bibitem[{Xu and Klabjan(2023)}]{xu2022pareto}
Xu, M.; and Klabjan, D. 2023.
\newblock Pareto Regret Analyses in Multi-objective Multi-armed Bandit.
\newblock In \emph{International Conference on Machine Learning ({ICML})}.

\bibitem[{Zeng, Tang, and Ding(2026)}]{zeng2026metarouter}
Zeng, J.; Tang, M.; and Ding, N. 2026.
\newblock Learning to Route {LLM}s from Implicit Cost-Performance Preferences
  via Meta-Learning.
\newblock arXiv:2606.06178.

\bibitem[{Zheng et~al.(2023)Zheng, Chiang, Sheng, Zhuang, Wu, Zhuang, Lin, Li,
  Li, Xing, Zhang, Gonzalez, and Stoica}]{zheng2023judging}
Zheng, L.; Chiang, W.-L.; Sheng, Y.; Zhuang, S.; Wu, Z.; Zhuang, Y.; Lin, Z.;
  Li, Z.; Li, D.; Xing, E.~P.; Zhang, H.; Gonzalez, J.~E.; and Stoica, I. 2023.
\newblock Judging {LLM}-as-a-Judge with {MT-Bench} and Chatbot Arena.
\newblock In \emph{Conference on Neural Information Processing Systems
  ({NeurIPS})}, volume~36.

\bibitem[{Zhong et~al.(2024)Zhong, Liu, Chen, Hu, Zhu, Liu, Jin, and
  Zhang}]{zhong2024distserve}
Zhong, Y.; Liu, S.; Chen, J.; Hu, J.; Zhu, Y.; Liu, X.; Jin, X.; and Zhang, H.
  2024.
\newblock {DistServe}: Disaggregating Prefill and Decoding for
  Goodput-optimized Large Language Model Serving.
\newblock In \emph{{USENIX} Symposium on Operating Systems Design and
  Implementation ({OSDI})}, 193--210.

\bibitem[{Ziller et~al.(2026)Ziller, Ilager, Tundo, Bartocci, Mariani, and
  Brandic}]{ziller2026greenserv}
Ziller, T.; Ilager, S.; Tundo, A.; Bartocci, E.; Mariani, L.; and Brandic, I.
  2026.
\newblock {GreenServ}: Energy-Efficient Context-Aware Dynamic Routing for
  Multi-Model {LLM} Inference.
\newblock arXiv:2601.17551.

\bibitem[{Zou et~al.(2023)Zou, Wang, Carlini, Nasr, Kolter, and
  Fredrikson}]{zou2023universal}
Zou, A.; Wang, Z.; Carlini, N.; Nasr, M.; Kolter, J.~Z.; and Fredrikson, M.
  2023.
\newblock Universal and Transferable Adversarial Attacks on Aligned Language
  Models.
\newblock arXiv:2307.15043.

\end{thebibliography}
\end{document}